\documentclass[letterpaper]{article} 
\usepackage{aaai2027}  
\usepackage[hyphens]{url}  
\usepackage{graphicx} 
\usepackage{natbib}  
\usepackage{caption} 
\usepackage{algorithm}

\usepackage{newfloat}
\usepackage{listings}
\DeclareCaptionStyle{ruled}{labelfont=normalfont,labelsep=colon,strut=off} 
\floatstyle{ruled}
\newfloat{listing}{tb}{lst}{}
\floatname{listing}{Listing}

\usepackage{booktabs}

\usepackage{amsmath}
\usepackage{amssymb}
\usepackage{amsthm}
\usepackage{mathtools}
\usepackage{physics}
\usepackage{algorithm}
\usepackage{algpseudocode}

\newcommand{\Lanch}{\mathcal{L}_{\mathrm{anch}}}

\newcommand{\Ldata}{\mathcal{L}_{\mathrm{data}}}
\newcommand{\Lphys}{\mathcal{L}_{\mathrm{phys}}}
\newcommand{\Aop}{\mathcal{A}}
\renewcommand{\norm}[1]{\left\lVert #1 \right\rVert}
\DeclareMathOperator*{\E}{\mathbb{E}}

\newtheorem{theorem}{Theorem}
\newtheorem{proposition}{Proposition}
\newtheorem{lemma}{Lemma}

\newtheorem{remark}{Remark}
\newtheorem{corollary}{Corollary}
\providecommand{\abs}[1]{\lvert #1\rvert}\providecommand{\MTtheory}{Section~3} 
\providecommand{\MTmethod}{Section~4}          
\providecommand{\MTexp}{Section~6}             
\providecommand{\MTthmroll}{Theorem~1}         
\providecommand{\MTpropdeg}{Proposition~1}     
\providecommand{\MTremfixed}{Remark~1}         
\providecommand{\MTeqroute}{Eq.~(6)}           
\providecommand{\MTeqladder}{Eq.~(7)}          
\providecommand{\MTeqanch}{Eq.~(9)}            
\providecommand{\MTeqspread}{Eq.~(10)}         
\providecommand{\MTeqphys}{Eq.~(13)}           

\title{Semigroup-Consistent Neural Operators for Long-Horizon Prediction}
\author{
     Muhammad Waasif Nadeem\equalcontrib,
     Jephte Abijuru\equalcontrib,
     Mayank Nagda, 
     Phil Ostheimer, 
     Yannick Werner, 
     Akashdeep Kamra, 
     Artur Widera, 
     Marius Kloft, 
     Sophie Fellenz
}

\affiliations{

    RPTU University Kaiserslautern-Landau\\
    Gottlieb-Daimler-Strasse, 67663 Kaiserslautern, Germany\\
    waasif.nadeem@rptu.de
}

\begin{document}

\maketitle

\begin{abstract}
Neural operators for time-dependent PDEs are commonly deployed through autoregressive rollout, repeatedly applying a learned one-step map to generate long trajectories. Although such models may achieve low one-step error, their predictions can drift over long rollouts, a failure that has been observed across architectures and datasets. We identify the source of this drift: the true solution operator of an autonomous evolution PDE obeys a semigroup law, so a prediction over a long interval must agree with the same prediction built by composing shorter steps. We show that this composition defect is provably independent of one-step error and compounds under rollout, even when one-step predictions are accurate. Penalizing this defect directly, however, admits trivial solutions, since the semigroup law can be enforced against the operator's own predictions. We therefore introduce anchored semigroup-consistency training, which grounds each composition in observed trajectories instead. The objective admits two instantiations selected by operator class: a data anchor for step-conditioned operators and a physics-augmented hybrid anchor for fixed-step operators, neither of which requires modification to the model architecture or data pipeline. Across six PDEBench tasks and a range of neural-operator backbones, our objective attains lower long-horizon rollout error than state-of-the-art rollout-stabilization methods such as the pushforward trick and PDE-Refiner.
\end{abstract}

\begin{links}
    \link{Code}{https://github.com/waasifnadeem/Semigroup-Consistent-Neural-Operators}
\end{links}

\section{Introduction}
\begin{figure*}[t]
  \centering
  \includegraphics[width=0.8\linewidth]{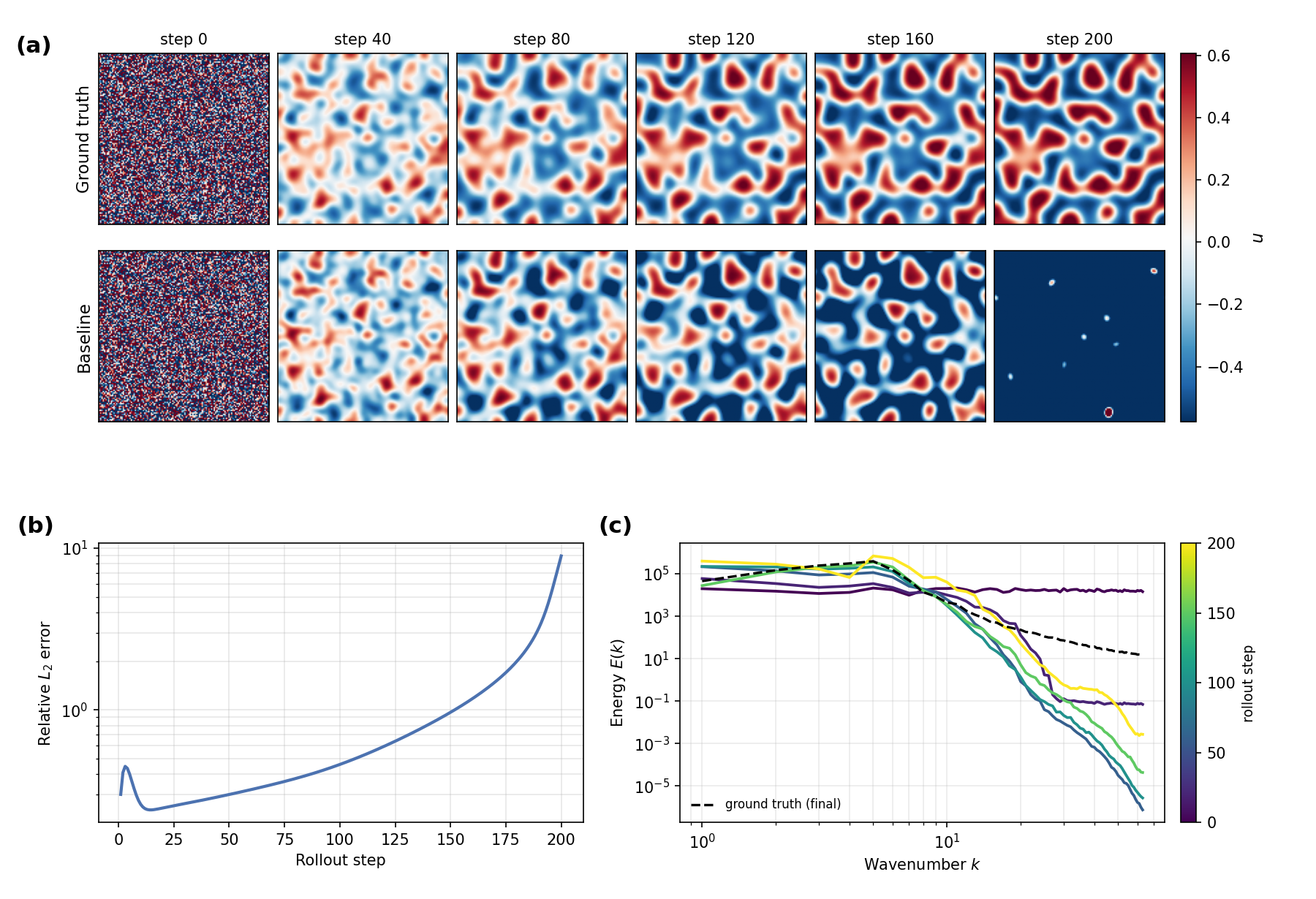}
  \caption{%
    Diffusion--reaction 2D, RNO baseline \citep{ye2025rno}; one test
    trajectory, chosen to illustrate the failure mode (aggregate errors in
    Section~\ref{sec:experiments}). (a)~Rollout over 200 steps
    ($\Delta t{=}0.05$), with the model trained on 50-step windows: the
    Turing pattern degrades by roughly step~120 and collapses to the field
    floor with isolated spikes by step~200. (b)~Relative $L_2$ error over
    the same rollout. (c)~Intermediate steps
    over-smooth; the final step accumulates spurious high-wavenumber
    energy.}
  \label{fig:teaser}
\end{figure*}

Many important applications of PDE simulation require accurate predictions far beyond the horizon at which a model was supervised during training. In reaction-diffusion systems, for example, the spatial patterns of interest emerge only over hundreds of timesteps (Figure~\ref{fig:teaser}a), so the quantity that matters is only defined at a horizon far longer than any single supervised transition.

Neural operators, which learn the solution operator of time-dependent PDEs directly from data \citep{li2021fno,kovachki2023neural}, are exactly such a case. They are trained as one-step maps but applied autoregressively at inference, so the supervised horizon is a single step while the deployment horizon is the full trajectory \citep{li2022learning}. This gap is not a minor effect: \citet{stresstest2025} finds that rollout instability persists across architectures with different inductive biases, and that in-distribution accuracy does not reliably predict robustness under structured shift, including shift in the rollout horizon \citep{mccabe2023towards,koehler2024apebench}. Figure~\ref{fig:teaser} shows this gap concretely: an operator supervised on 50-step windows tracks the dynamics well past its training horizon before degrading, and
by step 200 has collapsed entirely.

This instability is usually attributed to the accumulation of approximation errors. It has a second source, which we call the composition defect. The solution operator of an autonomous problem satisfies a semigroup law: a prediction over a long interval must agree with the same prediction built by composing shorter steps, and with the observed evolution over that interval. A learned operator can violate this law even when its individual steps are accurate, since training constrains no composed prediction. Per-step accuracy does not bound the defect: we construct a family whose one-step error is arbitrarily small while its composition defect is arbitrarily large, so the defect compounds over the full rollout unchecked by anything training controls.

Controlling the defect therefore calls for a training signal on composed predictions. A consistency penalty forcing predictions from different step decompositions to agree supplies such a signal, and prior work enforces the semigroup law in this self-referential form \citep{chen2023deeposg,shikhman2026semigroup}, but on its own it admits degenerate minimizers: a family that contracts at a constant rate toward an arbitrary state satisfies the penalty exactly while bearing no relation to the dynamics. This offers one explanation for the mixed effect of semigroup regularization reported by \citet{shikhman2026semigroup}.

We introduce anchored semigroup-consistency (ASG) training, which scores compositions against observed trajectory data rather than against each other, ruling out these minimizers and constraining rollout error itself. We give two instantiations: a data anchor, which scores multi-jump routes against observed states (unlike the pushforward trick \citep{brandstetter2022message}, the composed prediction is itself the loss target), and a hybrid anchor, which adds a physics residual where the data alone leaves the composition unconstrained.

\paragraph{Contributions.}
\begin{itemize}
\item We identify the composition defect as a second source of rollout error, independent of one-step error, and give a rollout bound that separates the two contributions (Sections~\ref{sec:motivation} and~\ref{sec:theory}).
\item We derive the anchored objective and prove that no penalty formed from the operator's own predictions can bound rollout error, which is what makes the anchor necessary; both the data and the hybrid physics instantiation require no change to architecture or data pipeline (Section~\ref{sec:method}).
\item In the fixed-step regime, across six PDEBench tasks, the hybrid anchor achieves the lowest long-horizon rollout error against Pushforward and PDE-Refiner (Section~\ref{sec:experiments}).

\item For step-conditioned operators, the data anchor outperforms the corresponding unanchored semigroup-consistency objective on the same tasks (Section~\ref{sec:experiments}).
\end{itemize}

\section{Motivation}
\label{sec:motivation}

\paragraph{Problem Setup}
We consider an autonomous evolution PDE $\partial_t u=D(u,f)$ on a state space $\mathcal X$, whose uniform time discretization has one-step flow $\mathcal{F}:\mathcal X\to\mathcal X$, unknown and generally nonlinear. Trajectories are $(u_n)_{n=0}^{N}$ with $u_{n+1}=\mathcal{F}(u_n)$, and given observed trajectories we approximate $\mathcal{F}$ with a neural operator $\widehat{\mathcal{F}}_\theta$. Standard autoregressive training minimizes the one-step regression objective, with the expectation over adjacent pairs $(u_n,u_{n+1})$ drawn from observed trajectories,
\begin{align}\label{eqn:onestep_autoregressive}
    \mathcal{L}_{\mathrm{1step}}(\theta)
=
\mathbb{E}
\left[
\left\|
u_{n+1}
-
\widehat{\mathcal{F}}_\theta(u_n)
\right\|_2^2
\right].
\end{align}
At inference time, the learned operator is applied autoregressively:
$\widehat{u}_{n+1}
=
\widehat{\mathcal{F}}_\theta(\widehat{u}_n),
\qquad
\widehat{u}_0=u_0$, so that
$\widehat{u}_n=\widehat{\mathcal{F}}_\theta^{\,n}(u_0)$, where
$\widehat{\mathcal{F}}_\theta^{\,n}$ denotes the $n$-fold composition of
$\widehat{\mathcal{F}}_\theta$ with itself.

\paragraph{Instability of autoregressive rollouts over long horizons}
To formalize this error accumulation, let $e_n=\widehat{u}_n-u_n$ denote the rollout error at time $n$. Since $\widehat{u}_{n+1}=\widehat{\mathcal{F}}_\theta(\widehat{u}_n)$ and $u_{n+1}=\mathcal{F}(u_n)$, adding and subtracting $\widehat{\mathcal{F}}_\theta(u_n)$ gives
\begin{equation}\label{eqn:one_step_error_decomposition}
    e_{n+1}
=
\underbrace{
\widehat{\mathcal{F}}_\theta(u_n+e_n)
-
\widehat{\mathcal{F}}_\theta(u_n)
}_{\text{propagation of the current error}}
+
\underbrace{
\widehat{\mathcal{F}}_\theta(u_n)
-
\mathcal{F}(u_n)
}_{\text{new one-step error}}.
\end{equation}
This decomposition exposes two mechanisms of error growth. First, the learned dynamics may amplify errors already present in the predicted state. When $\widehat{\mathcal{F}}_\theta$ is differentiable and $e_n$ is small, this propagation is locally governed by
\begin{equation}\label{eqn:jacobian}
    \widehat{\mathcal{F}}_\theta(u_n+e_n)
-
\widehat{\mathcal{F}}_\theta(u_n)
\approx
J(u_n)\,e_n,
\end{equation}
where $J(u_n)$ denotes the Jacobian of $\widehat{\mathcal{F}}_\theta$ at
$u_n$~\cite{pascanu2013difficulty,mikhaeil2022difficulty,mccabe2023towards}.

Second, each step introduces a local approximation error $\widehat{\mathcal{F}}_\theta(u_n)-\mathcal{F}(u_n)$. While one-step training controls the latter on states from observed trajectories, autoregressive inference evaluates the operator on the generated states $(\widehat{u}_n)_{n=0}^{N}$, which may be poorly represented during training as the predicted trajectory departs from the true
one~\cite{ross2011reduction,bengio2015scheduled,venkatraman2015improving}.

Both terms of~\eqref{eqn:one_step_error_decomposition} are controlled, in principle, by making $\widehat{\mathcal{F}}_\theta$ accurate wherever it is evaluated. Deployment, however, fixes no such thing: a horizon may be covered by unit steps, by one long query at lower sequential cost, or by any pattern between. Write $\mathcal{S}_k$ for the exact evolution over $k$ steps and $\widehat{\mathcal{S}}_{\theta,k}$ for the learned one, with \emph{unit head}
$\widehat{\mathcal{S}}_{\theta,1}=\widehat{\mathcal{F}}_\theta$, so that $\mathcal{S}_k=\mathcal{F}^{k}$ and autoregressive rollout is the all-unit-step route through this family. A step-conditioned operator exposes every head $\widehat{\mathcal{S}}_{\theta,k}$ directly, while a fixed-step operator generates its family by iteration of the unit head; the distinction matters below and is settled in Section~\ref{sec:theory}. The true family satisfies the discrete semigroup law~\cite{pazy1983semigroups,engel2000oneparameter}
\begin{equation}\label{eqn:semigroup_law}
    \mathcal{S}_{a+b}
=
\mathcal{S}_a\circ\mathcal{S}_b,
\qquad a,b\ge 0,
\qquad \mathcal{S}_0=\mathrm{Id},
\end{equation}
so every route to a horizon returns the same state. The one-step
objective~\eqref{eqn:onestep_autoregressive} constrains a single member of this family and says nothing about the rest, so a learned family can be accurate at $k{=}1$ and route-dependent everywhere else. Long-horizon accuracy therefore asks for more than an accurate step: the learned family must satisfy the same semigroup law as the true one, agreeing across step decompositions and with the observed evolution. Section~\ref{sec:theory} makes this requirement precise and Section~\ref{sec:method} turns it into a training objective.

\section{Theoretical Analysis}
\label{sec:theory}

We make the requirement of Section~\ref{sec:motivation} precise for
step-conditioned operators, whose free multi-step heads make the composition
defect a live quantity; fixed-step operators are settled by
Remark~\ref{rem:fixedstep}. We separate the rollout error into a one-step
term and a defect, show neither controls the other, show that no penalty
built from the operator alone reaches either, and show that scoring routes
against recorded states reaches both. Full proofs are in Appendix~A.

\paragraph{Assumptions and notation (A1).}
We fix a horizon cap $H$ and analyze the family
$\{\widehat{\mathcal{S}}_{\theta,k}\}_{k\le H}$ of
Section~\ref{sec:motivation} on a set $K\subseteq\mathcal X$ containing the
true trajectory and forward-invariant under both the true and the learned
family ($\widehat{\mathcal{S}}_{\theta,k}(K)\subseteq K$, $k\le H$). The
unit head $\widehat{\mathcal{F}}_\theta$ is assumed $L$-Lipschitz on $K$:
a hypothesis on the learned operator, not a consequence of the dynamics,
and the only regularity we impose; the multi-step heads carry no Lipschitz
control. Write $\Lambda_k:=\sum_{j=0}^{k-1}L^{j}$, so $\Lambda_0=0$,
$\Lambda_1=1$.

Three quantities govern the analysis: the horizon-$k$ query error
$\gamma_k$, which a user of the model experiences; the one-step error
$\varepsilon$, which one-step training minimizes; and the composition defect
$\delta_H$, of which it never forms a training example,
\begin{equation}
\label{eq:quantities}
\begin{aligned}
\gamma_k(u)&:=\norm{\widehat{\mathcal{S}}_{\theta,k}(u)-\mathcal{S}_k(u)},\\
\varepsilon:&=\sup_{u\in K}
\norm{\widehat{\mathcal{F}}_\theta(u)-\mathcal{F}(u)},\\
\delta_H&:=\sup_{u\in K}\ \max_{2\le k\le H}
\norm{\widehat{\mathcal{S}}_{\theta,k}(u)
-\widehat{\mathcal{F}}_\theta\big(\widehat{\mathcal{S}}_{\theta,k-1}(u)\big)}.
\end{aligned}
\end{equation}
Restricting the defect to \emph{adjacent} splits is no restriction: any two
routes to a common horizon disagree by a weighted sum of these increments,
the weights powers of $L$ (Lemma~A.1).

\subsection{Two Independent Sources}

\begin{theorem}[Rollout bound]
\label{thm:rollout}
Under \textup{(A1)}, for every $u\in K$ and $1\le k\le H$,
\[
\gamma_k(u)\ \le\
\underbrace{\varepsilon\,\Lambda_k}_{\text{one-step error}}
\ +\ \underbrace{\delta_H\,\Lambda_{k-1}}_{\text{composition defect}}.
\]
\end{theorem}
\begin{proof}[Idea of proof]
Insert the unit composition $\widehat{\mathcal{F}}_\theta^{\,k}(u)$ between
the query and the truth and telescope each gap one factor at a time: the
first exchanges a direct head for one more unit factor, isolating an
adjacent-split defect; the second exchanges the learned unit head for the
true one along the trajectory, isolating a one-step disagreement. Each atom
is transported to the final time with weight a power of $L$, and the two
geometric sums give $\Lambda_k$ and $\Lambda_{k-1}$ (Lemma~A.1).
\end{proof}

The two terms are the two mechanisms of Section~\ref{sec:motivation} on one
right-hand side. Whether the bound says anything depends on $\Lambda_k$: at
most $k$ for a non-expansive unit head and $1/(1-L)$ when $L<1$, but
geometric for $L>1$ --- over a 200-step rollout even $L=1.05$ gives
$\Lambda_k\approx3\cdot10^{5}$. Since $\varepsilon$ enters multiplied by
$\Lambda_k$, driving the one-step error down cannot rescue a rollout whose
learned step is expansive~\citep{mccabe2023towards}.

The bound would say nothing new if $\varepsilon$ controlled $\delta_H$. It
does not, and both directions fail. One witness recurs below: for fixed
$c\in\mathcal X$ and $\lambda<1$, the \emph{contracting family}
$\widehat{\mathcal{S}}_{\theta,k}(u)=c+\lambda^{k}(u-c)$ composes exactly,
$\widehat{\mathcal{S}}_{\theta,a+b}
=\widehat{\mathcal{S}}_{\theta,b}\circ\widehat{\mathcal{S}}_{\theta,a}$,
while bearing no relation to $\mathcal{F}$.

\begin{lemma}[Independence]
\label{lem:independence}
For every $M>0$ and $H\ge2$ there are families satisfying \textup{(A1)}
with \textup{(i)} $\varepsilon=0$ and $\delta_H\ge M$, and \textup{(ii)}
$\delta_H=0$ and $\varepsilon\ge M$: an exact unit head with an offset
depth-$2$ head realizes \textup{(i)}, and the contracting family realizes
\textup{(ii)} \textup{(}proof in Appendix~A\textup{)}.
\end{lemma}

Case (i) is invisible to one-step supervision, which constrains the unit
head and therefore only its own composition. The natural response is to
penalize disagreement between routes to a common horizon, which a
step-conditioned operator can measure without ground truth. Case (ii)
rules this out, and not only for one choice of penalty.

\begin{proposition}[Self-consistency is not a surrogate]
\label{prop:degenerate}
Let $\mathcal C$ be any functional of the learned family vanishing whenever
the family is exactly self-consistent on $K$. Then for every $M>0$ there is
a family satisfying \textup{(A1)} with $\mathcal C=0$ and
$\varepsilon\ge M$; consequently no $\varphi$ with $\varphi(0)<\infty$
satisfies $\varepsilon\le\varphi(\mathcal C)$, nor
$\gamma_k\le\varphi(\mathcal C)$ for any $k\le H$.
\end{proposition}

The contracting family witnesses this for every $\mathcal C$ at once, and
the obstruction is structural: $\mathcal C$ never evaluates $\mathcal{F}$,
so it cannot separate a family that reproduces the dynamics from one that
merely composes consistently. Controlling the defect requires an external
reference.

\subsection{Anchoring Bounds Both Sources}
\label{sec:mot-sufficiency}

That reference is already in the data: the observed flow
$\mathcal{S}_{k}(u_n)=u_{n+k}$ is a recorded snapshot, and can be the
common target every route is scored against. For a route
$r=(d_1,\dots,d_J)$ write $\widehat{\mathcal{S}}_{\theta,r}
:=\widehat{\mathcal{S}}_{\theta,d_J}\circ\cdots\circ
\widehat{\mathcal{S}}_{\theta,d_1}$, $|r|:=\sum_i d_i$, and let
\begin{equation}
\label{eq:route}
\rho_r(u):=\norm{\widehat{\mathcal{S}}_{\theta,r}(u)-\mathcal{S}_{|r|}(u)}
\end{equation}
score a route against the truth rather than a sibling route. For
$1\le T\le H$ let $r_i:=(i,1^{\,T-i})$ be one jump of length $i$ followed
by $T-i$ unit steps, and define the \emph{anchored penalty} and its level
\begin{equation}
\label{eq:ladder}
\begin{aligned}
&\mathcal R_T(u):=\frac{1}{T}\sum_{i=1}^{T}\rho_{r_i}(u)^2, \\
&\eta:=\max_{T\le H}\ \sup_{u\in K}\ \mathcal R_T(u)^{1/2}.
\end{aligned}
\end{equation}
These routes interpolate between the direct query ($i=T$) and the unit
composition ($i=1$), and at $T=1$ the single route is
$\norm{\widehat{\mathcal{F}}_\theta(u)-\mathcal{F}(u)}$: one-step
supervision is~\eqref{eq:ladder} at $T=1$, not a separate ingredient
beside it.

\begin{theorem}[The anchored penalty is a faithful surrogate]
\label{thm:surrogate}
Under \textup{(A1)}, with $\eta$ as in~\eqref{eq:ladder}:
\textup{(i)} $\rho_{r_i}(u)\le\sqrt{T}\,\eta$ for every route, $u\in K$ and
$T\le H$, so the direct query and the unit composition both lie within
$\sqrt{T}\,\eta$ of the truth with no geometric factor; moreover
$\varepsilon\le\eta$ and $\delta_H\le2\sqrt{H}\,\eta$.
\textup{(ii)} Conversely
$\eta\le\varepsilon\,\Lambda_H+\delta_H\,\Lambda_{H-1}$
\textup{(}proof in Appendix~A\textup{)}.
\end{theorem}

Part~(i) is the reason to adopt the objective and part~(ii) the reason it
is safe: one trainable quantity controls every route at $\sqrt{T}$ where
Theorem~\ref{thm:rollout} carried $\Lambda_k$, while an operator already
accurate and consistent attains a small penalty, so the anchored term does
not compete with the supervision it extends.

\begin{remark}[Fixed-step operators]
\label{rem:fixedstep}
A fixed-step operator has no free multi-step heads, so $\delta_H\equiv0$
and the bound collapses to $\gamma_k\le\varepsilon\,\Lambda_k$. It does not
violate a semigroup law; it satisfies one exactly, generated by the wrong
unit head, so Proposition~\ref{prop:degenerate} applies with full force:
its consistency certifies nothing, and one-step accuracy is formally
sufficient yet useless wherever $\Lambda_k$ is large. Anchoring still
applies, because $\mathcal{S}_{a+b}(u_0)=\mathcal{S}_b(u_a)$ with $u_a$
recorded: each residual
$\norm{\widehat{\mathcal{F}}_\theta^{\,b}(u_a)-u_{a+b}}$ is a route
residual of~\eqref{eq:route} launched at an observed state and is bounded
by Theorem~\ref{thm:surrogate}(i) without passing through $\Lambda$. What
anchoring supplies here is horizon control rather than defect control, and
the hybrid anchor of Section~\ref{sec:method} is built on these residuals.
\end{remark}

Both theorems are worst-case statements about minimizers, with $\eta$ a
supremum over $K$ where training minimizes an empirical mean, so they
describe what the loss optimizes toward rather than what a finite run
returns (Appendix~A); they cover the anchored residuals of both
instantiations, while the physics residual of Section~\ref{sec:method}
lies outside their scope. Neither the Lipschitz constant $L$ nor the
invariant set $K$ is enforced in our experiments: (A1) is an
assumption of the analysis, not a property we verify for trained models.
Section~\ref{sec:experiments} measures whether
the objective reaches a small $\eta$ without costing one-step accuracy.

\section{Anchored Semigroup-Consistency Training}
\label{sec:method}

Theorem~\ref{thm:surrogate} becomes a training objective by adding to the
one-step loss $\Ldata$ of~\eqref{eqn:onestep_autoregressive} an anchored
consistency term $\Lanch$, which scores composed predictions against observed
states, and a Crank--Nicolson residual $\Lphys$, which scores the unit steps
interior to those compositions against the generator, as in physics-informed
training \citep{raissi2019physics}:
\begin{equation}
\label{eq:obj}
\mathcal{L}=\lambda_{\mathrm{data}}\Ldata
+\lambda_{\mathrm{anc}}\Lanch
+\lambda_{\mathrm{phy}}\Lphys ,
\end{equation}
with $\lambda_{\mathrm{phy}}=0$ for the data anchor, whose variable-jump
routes admit no residual, as explained at the end of this section.

Each anchor builds predictions $\{\widehat{u}_r\}_{r=1}^{R}$ that should all
equal one observed endpoint $u_{n+T}$, reached from observations by different
routes, and penalizes each route's distance to it together with the routes'
mutual disagreement:
\begin{align}
\label{eq:lanchor}
\Lanch&=\E\Big[\tfrac{1}{R}\textstyle\sum_{r}
\norm{u_{n+T}-\widehat{u}_r}^2
+\lambda_{\mathrm{spr}}\mathcal{D}\Big],\\
\label{eq:spread}
\mathcal{D}&=\kappa\,\log\!\sum_{j<l}
\exp\!\big(\norm{\widehat{u}_j-\widehat{u}_l}^2/\kappa\big),
\end{align}
a smooth maximum over pairwise discrepancies that concentrates the penalty
on the most discrepant pair as $\kappa\to0$. The first term
of~\eqref{eq:lanchor} is the anchored route residual of~\eqref{eq:route},
and the trained objective is a sampled surrogate of~\eqref{eq:ladder}:
partitions are drawn at depths $q\ge2$, the ladder routes lie in the
support of the sampler, and the depth-one direct route appears only as the
leading jump of deeper partitions (Appendix B). The spread
term bounds nothing on its own, by Proposition~\ref{prop:degenerate}, and
acts only as a regularizer pulling the routes together once each is
already pinned to the endpoint. Here $T\le H$ is the labeled horizon of a
training window; weights and schedules are in Appendix B.
The anchors differ only in how routes are generated, which the operator
class dictates.

\paragraph{Data anchor: variable-jump routes.}
\label{sec:method-data}
For a step-conditioned operator a route decomposes the interval into jumps of
different sizes. Fix a labeled pair $(u_n,u_{n+T})$; for each depth
$q\in\{2,\dots,J{+}1\}$, with $J$ the number of sampled depths per labeled
pair (Appendix B), draw an ordered partition
$(d_1,\dots,d_q)$ of $T$ and compose
\begin{equation}
\label{eq:route-data}
\widehat{u}_r=\widehat{\mathcal{S}}_{\theta,d_q}\circ\cdots\circ
\widehat{\mathcal{S}}_{\theta,d_1}(u_n),
\end{equation}
all anchored to $u_{n+T}$, in the notation of~\eqref{eq:route}. Depth $q$
supplies $\binom{T-1}{q-1}$ candidate routes per labeled pair, of which one
is drawn. On a fixed-step operator every partition of $T$ yields the same
composition (Remark~\ref{rem:fixedstep}), so the hybrid anchor is used
instead.

\paragraph{Hybrid anchor: variable-launch routes.}
\label{sec:method-hybrid}
For a fixed-step operator a route starts from a different observed state and
iterates the unit map to the endpoint, which trains the iteration deployed at
inference. From launch offsets $A=\{0,a_1,\dots\}$ at observed steps,
\begin{equation}
\label{eq:route-hyb}
\widehat{u}_r=\widehat{\mathcal{F}}_\theta^{\,T-a_r}(u_{n+a_r}),
\end{equation}
again anchored to $u_{n+T}$. Each route realizes one factorization
$\mathcal{S}_T=\mathcal{S}_{T-a_r}\circ\mathcal{S}_{a_r}$ of the true law,
and the routes together impose an implicit semigroup structure on an
operator that cannot express one directly. With a single route ($A=\{0\}$)
the spread term is empty and~\eqref{eq:lanchor} reduces to multi-step
rollout training \citep{ye2025rno}, of which the pushforward trick
\citep{brandstetter2022message} is the variant that backpropagates only
through the final step; new here are the multiple launches and the term
coupling them. Rollouts use truncated backpropagation for memory
(Appendix B).

Writing $\widehat{u}_r^{\,k}$ for the state of route $r$ after $k$ unit steps,
with generator $\Aop(u)=D(u,f)$ and base step $\tau$, the residual and its
loss are
\begin{equation}
\label{eq:rphys}
\begin{aligned}
\pi_r^{\,k}&=\widehat{u}_r^{\,k+1}-\widehat{u}_r^{\,k}-\tfrac{\tau}{2}\big(\Aop(\widehat{u}_r^{\,k})
+\Aop(\widehat{u}_r^{\,k+1})\big),\\
\Lphys&=\E\Big[\textstyle\sum_{r}w_r\sum_{k}
\norm{\pi_r^{\,k}}^2\Big],
\end{aligned}
\end{equation}
with $w_r$ normalizing each route's residual sum to a per-step mean. The
underlying difference quotient is consistent with the generator only across
a single step: across a jump it charges the true solution a residual that
grows with the jump length, so a jump version would penalize the correct
answer. The residual therefore attaches to launch routes rather than to the
objective as a whole, and what it enforces is the generator condition, not
the finite-time composition law, so it supplements rather than replaces
$\Lanch$. Truncation orders, the weights $w_r$, and quadrature by generator
class are in Appendix B.

\section{Related Work}
\label{sec:related}
\paragraph{Autoregressive neural operators.}
Learned surrogates for time-dependent PDEs span branch--trunk decompositions
\citep{lu2021deeponet}, maps between function spaces
\citep{kovachki2023neural}, spectral convolution \citep{li2021fno},
message passing \citep{brandstetter2022message}, and attention
\citep{wu2024transolver}. Despite differing inductive biases, they share a
deployment pattern: a map trained on a single transition is applied to its
own output, and error accumulates over that composition
\citep{mccabe2023towards,stresstest2025}. \citet{stresstest2025} report
that this degradation persists across every architecture they test and
that one-step accuracy does not predict which models remain stable, which
is why we treat the training objective rather than the parameterization as
the variable and hold the backbone fixed throughout
Section~\ref{sec:experiments}. None of these families constrains how its
predictions compose across step decompositions.
\paragraph{Stabilizing autoregressive rollout.}
Existing remedies intervene architecturally, by controlling instability-inducing spectral operations \citep{mccabe2023towards}, pairing a fitted linear propagator with a learned nonlinear correction \citep{li2026sgno}, or training through repeated application \citep{ye2025rno}; at the supervised transition, by evaluating the one-step map on self-generated states \citep{brandstetter2022message} or denoising each predicted step \citep{lippe2023pderefiner}; and at inference, by projecting predictions onto physically consistent states \citep{huang2026physicscorrect}. Read through Theorem~\ref{thm:rollout}, all three act on the one-step term $\varepsilon$. For step-conditioned operators, Lemma~\ref{lem:independence} shows no success on $\varepsilon$ bounds the defect $\delta_H$, which is nonzero already on inputs from the training distribution. 

\paragraph{Semigroup structure in operator learning.}
A smaller line of work treats the semigroup law as a training signal.
Deep-OSG \citep{chen2023deeposg} penalizes disagreement between step
decompositions at randomly sampled states and lags, with a secondary
variant scored against recorded snapshots; its reported method uses the
former. \citet{shikhman2026semigroup} subsequently find that penalizing
semigroup violation directly does not reliably reduce rollout error, which
Proposition~\ref{prop:degenerate} explains for any penalty formed from the
operator's own predictions. \citet{luo2026recovering} penalize semigroup violations in a time-conditioned flow and use them to select inference step sizes. Poseidon \citep{herde2024poseidon} instead uses all recorded time-point pairs as supervised examples, without composed predictions. An analogous anchoring appears in consistency
models for generative ODEs \citep{song2023consistency}, where
self-consistency along the probability-flow ODE is likewise pinned to data
at the boundary. We keep the composition penalty and anchor it, scoring
every horizon up to $H$ along the route deployment actually takes, and
give a physics-anchored form for fixed-step operators, where
self-consistency holds vacuously (Remark~\ref{rem:fixedstep}).

\section{Experiments}
\label{sec:experiments}

\begin{figure*}[t]
\centering
\includegraphics[width=2\columnwidth]{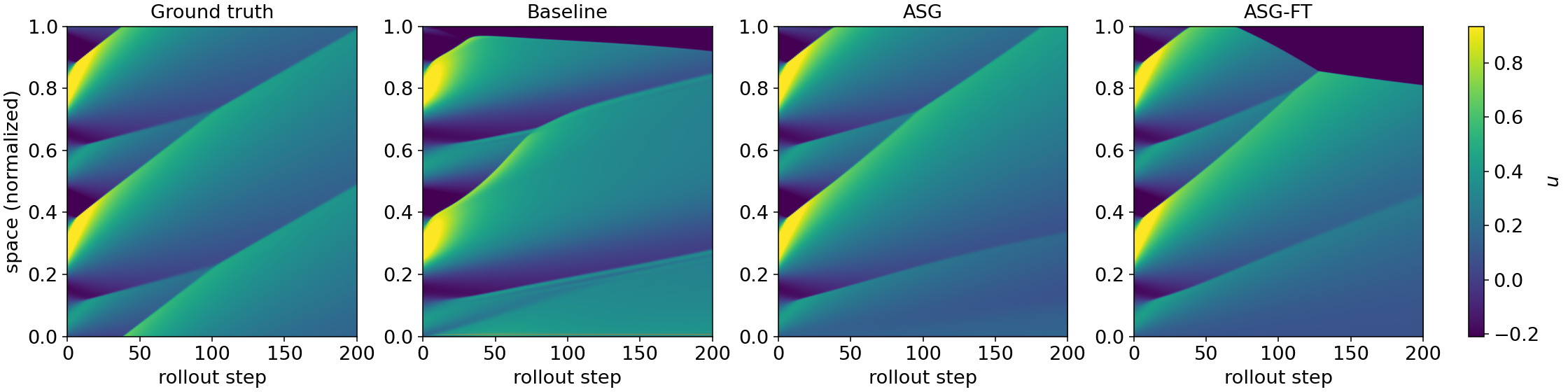}
\caption{\textbf{Structural preservation past the training horizon
(Burgers-1D, TC-Conv, step-conditioned).} Rollout extended to $4\times$
the training horizon, so the horizon rather than the trajectory is held
out.}
\label{fig:burgers-heatmap}
\end{figure*}

This section evaluates anchored semigroup-consistency (ASG) for long-horizon autoregressive PDE prediction, asking whether ASG improves rollout accuracy across PDEs and operator backbones, and whether the improvements are attributable to the anchor and transfer beyond the architectures of the main study. \textsc{ASG} denotes joint training from scratch with the anchored objective alongside the one-step loss; \textsc{ASG-FT} applies the same objective as a fine-tuning penalty to a converged baseline checkpoint. ASG-FT recovers much of the gain and is occasionally the strongest variant (Burgers-1D/RNO step-conditioned, $0.799$), but it does not recover the joint-training result where the baseline has settled into a degenerate solution, most visibly on Adv-1D and DS-1D. Joint training is the primary result throughout.

\subsection{Setup}
\label{sec:exp-setup}

We evaluate on six PDEBench tasks \citep{takamoto2022pdebench}, grouped by the character of the governing equations: 1D Burgers' equation (Burgers-1D) and 1D compressible Navier--Stokes (CFD-1D) are expansive, 1D linear advection (Adv-1D) is approximately neutral, and 2D compressible Navier--Stokes (NS-2D) and 2D diffusion--reaction (DR-2D) are dissipative. 1D diffusion--sorption (DS-1D) is sustained by an inhomogeneous boundary condition, so its interior dynamics do not fall into this grouping. Equation forms, coefficients, resolutions, and train/test splits are in Appendix~C.

Three backbones with distinct inductive biases, \textbf{FNO} \citep{li2021fno} (spectral), \textbf{RNO} \citep{ye2025rno} (rollout-stable) and \textbf{TC-Conv} (local convolutional), are each trained in both the fixed-step and step-conditioned regimes, taking \textsc{ASG-Hybrid} and \textsc{ASG-Data} respectively. The metric is the geometric mean of per-step nRMSE over a rollout extending to $4\times$ the training horizon (CFD-1D and NS-2D: $2\times$). All numbers are means over three seeds; training-horizon results and per-step curves are in Appendix~C.

\subsection{Results}

In 34 of the 36 cells of Table~\ref{tab:pdebench-seedavg} the ASG variant improves on its baseline (18 of 18 step-conditioned, 16 of 18 fixed-step). On the expansive tasks, the baselines diverge or destabilize across seeds (Burgers-1D/RNO averages $5.43$, and the stability-oriented RNO backbone is not exempt), while the best anchored variant stays bounded in every cell (Burgers-1D/RNO $5.43\to0.799$). On DS-1D the baseline instead collapses onto a near-flat field that ignores the driven front, and the anchor recovers much of it ($0.718\to0.255$, ASG-Data/FNO). On DR-2D every baseline is bounded, and all six backbone/class combinations improve, so the gain there is accuracy rather than recovered stability. The in-rollout residual is decisive where the discretization admits a faithful fixed-step approximation, carrying ASG-Hybrid on DS-1D to $0.102$ (FNO) and $0.108$ (RNO) against baselines near $0.77$; it is marginal on NS-2D and DR-2D, whose finite-volume data admits only an approximate spectral residual.

Adv-1D separates rollout failure from one-step difficulty. Linear transport has an easy one-step map and the baseline learns it, yet every baseline rollout sits between $0.712$ and $0.714$: the rolled-out field stops advecting altogether, freezing while the true solution is a traveling wave. No one-step quantity explains this. The frozen field is consistent with the degenerate minimizer of Proposition~\ref{prop:degenerate}, a map that composes consistently while bearing no relation to the dynamics. The anchor removes it on FNO ($0.019$, fixed-step) and reduces it on TC-Conv ($0.164$, step-conditioned) but not on RNO ($0.715$).

A few configurations do not improve. The fixed-step Burgers-1D/TC-Conv hybrids land above their baseline ($1.88$/$1.44$ against $0.998$), but that baseline is the strongest of the three on this task, against $2.910$ for FNO and $2.506$ for RNO, so the local convolutional bias already limits error growth and leaves little defect to remove (Figure~\ref{fig:burgers-heatmap} shows the step-conditioned case, where the anchor does help). Fixed-step Adv-1D/RNO ties rather than improves. On NS-2D, with dissipative dynamics and only 20 rollout steps, the baselines are themselves seed-unstable ($0.645$ to $3.02$), and the anchored variants improve on them, so the gain is seed stability more than accuracy. Fine-tuning is the weaker route on two tasks: it reverts to the frozen field on step-conditioned Adv-1D ($0.714$ for RNO and TC-Conv, $0.695$ for FNO) and leaves DS-1D near baseline in four of six cells (Table~\ref{tab:pdebench-seedavg}).

\begin{table*}[t]\centering
\footnotesize
\caption{Rollout GMean over the full rollout, means over three seeds, both operator classes. $n$=rollout steps. Bold is best of \{Baseline, ASG, ASG-FT\} within each operator class, per row. On NS-2D, DR-2D and DS-1D, fixed-step ASG-Hyb uses the physics residual for FNO and RNO;  TC-Conv uses anchor-only for these equations (ablation in Appendix~C).
}
\label{tab:pdebench-seedavg}
\begin{tabular}{l l r rrr rrr}
\toprule
& & & \multicolumn{3}{c}{Step-Conditioned} & \multicolumn{3}{c}{Fixed-Step} \\
\cmidrule(lr){4-6} \cmidrule(lr){7-9}
PDE & Backbone & $n$ & Baseline & ASG-Data & ASG-Data-FT & Baseline & ASG-Hyb & ASG-Hyb-FT \\
\midrule
Adv-1D & FNO & 200 & 0.712 & 0.698 & \textbf{0.695} & 0.714 & \textbf{0.019} & 0.714 \\
Adv-1D & RNO & 200 & 0.714 & \textbf{0.689} & 0.714 & 0.714 & 0.715 & 0.714 \\
Adv-1D & TC-Conv & 200 & 0.714 & \textbf{0.164} & 0.714 & 0.714 & \textbf{0.389} & 0.714 \\
\midrule
Burgers-1D & FNO & 200 & 1.935 & 0.838 & \textbf{0.785} & 2.910 & \textbf{0.614} & 0.707 \\
Burgers-1D & RNO & 200 & 5.429 & 1.160 & \textbf{0.799} & 2.506 & 0.643 & \textbf{0.631} \\
Burgers-1D & TC-Conv & 200 & 1.887 & \textbf{0.488} & 0.526 & \textbf{0.998} & 1.878 & 1.441 \\
\midrule
CFD-1D & FNO & 100 & 0.620 & \textbf{0.495} & 0.542 & 1.548 & \textbf{0.466} & 0.479 \\
CFD-1D & RNO & 100 & 0.899 & 0.680 & \textbf{0.538} & 1.916 & \textbf{0.471} & 0.472 \\
CFD-1D & TC-Conv & 100 & 0.769 & 0.619 & \textbf{0.598} & 2.289 & \textbf{0.572} & 1.093 \\
\midrule
NS-2D & FNO & 20 & 0.645 & 0.598 & \textbf{0.449} & 0.771 & \textbf{0.456} & 0.460 \\
NS-2D & RNO & 20 & 3.022 & 0.546 & \textbf{0.445} & 0.809 & \textbf{0.436} & 0.452 \\
NS-2D & TC-Conv & 20 & 1.013 & \textbf{0.523} & 0.529 & 1.569 & \textbf{0.513} & 0.534 \\
\midrule
DR-2D & FNO & 200 & 0.501 & 0.373 & \textbf{0.340} & 0.429 & \textbf{0.316} & 0.328 \\
DR-2D & RNO & 200 & 0.529 & \textbf{0.326} & 0.359 & 0.511 & 0.335 & \textbf{0.329} \\
DR-2D & TC-Conv & 200 & 0.226 & 0.169 & \textbf{0.114} & 0.210 & \textbf{0.125} & 0.236 \\
\midrule
DS-1D & FNO & 200 & 0.718 & \textbf{0.255} & 0.542 & 0.770 & \textbf{0.102} & 0.748 \\
DS-1D & RNO & 200 & 0.741 & \textbf{0.277} & 0.751 & 0.750 & \textbf{0.108} & 0.749 \\
DS-1D & TC-Conv & 200 & 0.490 & \textbf{0.290} & 0.494 & 0.506 & \textbf{0.241} & 0.490 \\
\bottomrule
\end{tabular}

\end{table*}

\subsection{Isolating the Anchor}
\label{sec:exp-baselines}

Pushforward \citep{brandstetter2022message} and PDE-Refiner \citep{lippe2023pderefiner} also target long-horizon stability, but both intervene at the supervised transition: pushforward evaluates the one-step map on self-generated states, and PDE-Refiner denoises each predicted step. The anchor instead scores the composition against an observed state at the horizon. In the fixed-step regime of Table~\ref{tab:baselines} the anchored variant attains the lowest error on all six tasks, most starkly on DS-1D ($0.102$ against $0.742$ and $0.741$). Both competitors do reduce error on the expansive tasks relative to the baseline, substantially so on Burgers-1D, but neither closes the gap the anchor does, and on CFD-1D both sit near or above their baseline ($1.29$ and $3.82$ against $1.55$) where the anchor reaches $0.47$. PDE-Refiner additionally pays $K$ refinement passes at inference; the anchor is a pure training objective. In the step-conditioned regime, Unanchored-SG keeps the route construction and removes only the anchor: it fails to separate from the baseline on Adv-1D ($0.712$), trails it on DR-2D ($0.554$ against $0.501$), and captures little of the anchored gain elsewhere. For fixed-step operators, a multi-step training (MST) control on Adv-1D, DS-1D and Burgers-1D, the ablation of the physics residual, and configuration details are in Appendix~C.

\begin{table}[t]\centering
\small
\caption{Anchor ablation and competitors (FNO), full-rollout GMean, grouped by operator class. Unanchored-SG (USG) ablates the anchor from the step-conditioned objective; Pushforward (PF) and PDE-Refiner (PDE-R) use a 2-step detached unroll with unit weight and $K{=}3$ refinement steps, respectively, except where a per-task sweep found better settings, which we use (Appendix~C). ASG columns give the better of the two anchored variants of that class from Table~\ref{tab:pdebench-seedavg}. Bold is best per class.}
\label{tab:baselines}
\begin{tabular}{l rr rrr}
\toprule
& \multicolumn{2}{c}{Step-Conditioned} & \multicolumn{3}{c}{Fixed-Step} \\
\cmidrule(lr){2-3} \cmidrule(lr){4-6}
PDE & USG & ASG & PF & PDE-R & ASG \\
\midrule
Adv-1D     & 0.712 & \textbf{0.695} & 0.714 & 0.714 & \textbf{0.019} \\
Burgers-1D & 1.529 & \textbf{0.785} & 1.306 & 2.285 & \textbf{0.614} \\
CFD-1D     & 0.597 & \textbf{0.495} & 1.294 & 3.819 & \textbf{0.466} \\
NS-2D      & 0.639 & \textbf{0.449} & 0.493 & 0.555 & \textbf{0.456} \\
DR-2D      & 0.554 & \textbf{0.340} & 0.408 & 0.383 & \textbf{0.316} \\
DS-1D      & 0.620 & \textbf{0.255} & 0.742 & 0.741 & \textbf{0.102} \\
\bottomrule
\end{tabular}

\end{table}

\subsection{Portability}
\label{sec:exp-transformer}
As a proof of concept beyond the three backbones of the main study, we applied ASG-Data to Transolver \citep{wu2024transolver}, an attention architecture trained with teacher forcing but evaluated on its own predictions, so never trained to be consistent with its own composition. We fine-tune the converged checkpoint rather than retraining, which avoids retraining a transformer from scratch. Whole-rollout relative $L_2$ falls from our reproduction's $0.0957$ to $0.0802$, with the gain concentrated at longer horizons: identical at step 1, and $0.139$ against $0.167$ at step 10. We report relative $L_2$ to stay comparable with the Transolver protocol. The defect is therefore not an artifact of the backbones we chose, and the anchor removes part of it post hoc, without architectural change.

\section{Conclusion}
\label{sec:conclusion}

Rollout error in autoregressive neural operators has two independent sources, and one-step training leaves the second, the composition defect, unconstrained. Anchoring composed predictions to observed states constrains it directly, without changing the architecture or the data pipeline. Across six PDEBench tasks and three backbones in both temporal regimes, the anchored objective improves on its baseline in 34 of 36 configurations, and in the fixed-step regime attains the lowest error of the methods we compare on all six tasks, by a factor of seven on DS-1D. It also removes a failure invisible to one-step metrics: on Adv-1D every baseline learns the one-step map and then freezes, predicting a stationary field where the solution is a traveling wave, and the anchor recovers the wave.

The evidence has clear edges. Where the dynamics are contractive and the rollout short, as on NS-2D, there is little accumulated defect to remove and the anchored variants separate from the baseline mainly by seed stability; where a backbone's inductive bias already limits error growth, as for TC-Conv on Burgers-1D, the objective adds variance rather than accuracy.

Beyond the autonomous setting studied here, the semigroup law generalizes to two-parameter families $U(t,s)=U(t,r)U(r,s)$ for driven and non-autonomous systems, where the composition constraint carries strictly more information and no analog of one-step training exists. Whether the anchored objective extends to that setting is left to future
work.

\section*{Acknowledgments}
The authors acknowledge support by the DFG through FOR 5359 (ID 459419731), TRR 375 (ID 511263698), SPP 2298 (ID 441826958), and SPP 2331 (IDs 441958259, 553345933, and 466468799), by the Carl Zeiss Foundation through the initiatives AI-Care and AI4ChemRisk, and by the BMFTR award 01IS24071A.

\bibliography{aaai2027}
\appendix

\counterwithin{theorem}{section}
\counterwithin{lemma}{section}
\counterwithin{proposition}{section}
\counterwithin{corollary}{section}
\counterwithin{remark}{section}

\section{Full Proofs and Additional Theory}
\label{app:extra}

All results use the standing assumptions (A1) of
Section~3. We use throughout that $K$ is forward-invariant
under the true flow as well as the learned family,
$\mathcal{F}(K)\subseteq K$ and
$\widehat{\mathcal{S}}_{\theta,k}(K)\subseteq K$ for $k\le H$, as (A1)
states. This is what permits the one-step atoms of~\eqref{eq:atoms} below
to be evaluated along $u^j=\mathcal{S}_j(s)$ for every $s\in K$ (proof of
Lemma~\ref{lem:atomic}) and the anchors to be re-based at
$\mathcal{S}_{i}(u)$ (proofs of Theorem~2(ii) and
Proposition~\ref{prop:depth}).

Results proved here carry section-prefixed numbers (Lemma~A.1 and so on);
unprefixed numbers refer to the main text, and we name the source
explicitly at first mention in each subsection.

\paragraph{Notation.}
We collect the symbols used below.

\begin{center}
\small
\begin{tabular}{@{}p{0.16\columnwidth}p{0.78\columnwidth}@{}}
\toprule
$H$ & horizon cap; the labeled horizon of a training window \\
$K$ & forward-invariant set containing the true trajectory \\
$L$ & Lipschitz constant of the \emph{learned} unit head
      $\widehat{\mathcal{F}}_\theta$ on $K$, assumed in (A1) \\
$\Lambda_k$ & $\sum_{j=0}^{k-1}L^{j}$, so $\Lambda_0=0$, $\Lambda_1=1$ \\
$\gamma_k(u)$ & horizon-$k$ query error
      $\norm{\widehat{\mathcal{S}}_{\theta,k}(u)-\mathcal{S}_k(u)}$,
      Eq.~(5) \\
$\varepsilon$ & one-step error,
      $\sup_{u\in K}\norm{\widehat{\mathcal{F}}_\theta(u)-\mathcal{F}(u)}$ \\
$\delta_H$ & composition defect over $k\le H$, Eq.~(5) \\
$\rho_r$ & residual of route $r$ against its anchor, Eq.~(6) \\
$\mathcal{L}_T$ & ladder $\{r_i=(i,1^{\,T-i})\}_{i\le T}$, the route set
      of Eq.~(7) \\
$\mathcal{R}_T$ & mean squared ladder residual
      $\tfrac1T\sum_{i=1}^{T}\rho_{r_i}^2$, Eq.~(7) \\
$\eta$ & attained anchored level,
      $\max_{T\le H}\sup_{u\in K}\mathcal{R}_T(u)^{1/2}$,
      Eq.~(7) \\
$\eta_{\max}$ & Eq.~(7) with the mean over the ladder
      replaced by the maximum; $\eta\le\eta_{\max}$ \\
$\varrho$ & contraction factor of the family~\eqref{eq:contracting};
      written $\lambda$ in Section~3 \\
$\sigma$ & Lipschitz constant of a composed block
      (Proposition~\ref{prop:depth}) \\
$\mu$ & logarithmic norm of the generator \\
\bottomrule
\end{tabular}
\end{center}

The theory below is stated over the ladder $\mathcal{L}_T$, exactly the
route set of the penalty~Eq.~(7); the sampled objective of
Appendix~B draws its routes per labeled pair, and $J$ there counts
sampled depths, a quantity with no counterpart in this section.

\subsection{Proof of Theorem~1: The Atomic Decomposition}
\label{app:pf-atomic}

\noindent\textbf{Theorem~1 (rollout bound, main text).}
\emph{Under \textup{(A1)}, for every $u\in K$ and $1\le k\le H$,}
\[
\gamma_k(u)\ \le\ \underbrace{\varepsilon\Lambda_k}_{\text{one-step error}}
\ +\ \underbrace{\delta_H\Lambda_{k-1}}_{\text{composition defect}} .
\]

\smallskip
The proof carries out a telescoping argument that is only sketched in
Section~3. Its starting point is the insertion of the
deployed unit rollout between the truth and the direct query: for $s\in K$
and $1\le k\le H$,
\begin{equation}
\label{eq:insertion}
\widehat{\mathcal{S}}_{\theta,k}(s)-\mathcal{S}_k(s)
=\Big(\widehat{\mathcal{S}}_{\theta,k}(s)
-\widehat{\mathcal{F}}_\theta^{\,k}(s)\Big)
+\Big(\widehat{\mathcal{F}}_\theta^{\,k}(s)-u^k\Big),
\end{equation}
with $u^k:=\mathcal{S}_k(s)$. Each gap telescopes into transported
\emph{atoms}: along $u^j=\mathcal{S}_j(s)$ set
\begin{equation}
\label{eq:atoms}
\alpha_j:=\widehat{\mathcal{F}}_\theta(u^j)-\mathcal{F}(u^j),\quad
\beta_\ell:=\widehat{\mathcal{S}}_{\theta,\ell}(s)
-\widehat{\mathcal{F}}_\theta\big(\widehat{\mathcal{S}}_{\theta,\ell-1}(s)\big),
\end{equation}
so $\norm{\alpha_j}\le\varepsilon$ and $\norm{\beta_\ell}\le\delta_H$ for
$2\le\ell\le H$ by~Eq.~(5), while $\beta_1=0$ under the
convention $\widehat{\mathcal{S}}_{\theta,0}:=\mathrm{Id}$, which we adopt
throughout, mirroring $\mathcal{S}_0=\mathrm{Id}$ in
Section~2.

\begin{lemma}[Atomic decomposition]
\label{lem:atomic}
Under \textup{(A1)}, for $s\in K$ and $1\le k\le H$:

\smallskip
\textup{(i)} \emph{(One-step family.)}
\begin{align}
\label{eq:tel-alpha}
\widehat{\mathcal{F}}_\theta^{\,k}(s)-u^k
&=\sum_{j=0}^{k-1}\Big[
\widehat{\mathcal{F}}_\theta^{\,k-1-j}\big(\widehat{\mathcal{F}}_\theta(u^j)\big)
\notag\\
&\hphantom{{}={}}
-\widehat{\mathcal{F}}_\theta^{\,k-1-j}\big(\mathcal{F}(u^j)\big)\Big],
\end{align}
\emph{and consequently}
$\norm{\widehat{\mathcal{F}}_\theta^{\,k}(s)-u^k}\le\varepsilon\Lambda_k$.

\smallskip
\textup{(ii)} \emph{(Defect family.)}
\begin{align}
\label{eq:tel-beta}
\widehat{\mathcal{S}}_{\theta,k}(s)-\widehat{\mathcal{F}}_\theta^{\,k}(s)
&=\sum_{\ell=2}^{k}\Big[
\widehat{\mathcal{F}}_\theta^{\,k-\ell}
\big(\widehat{\mathcal{S}}_{\theta,\ell}(s)\big)
\notag\\
&\hphantom{{}={}}
-\widehat{\mathcal{F}}_\theta^{\,k-\ell}\big(\widehat{\mathcal{F}}_\theta
(\widehat{\mathcal{S}}_{\theta,\ell-1}(s))\big)\Big],
\end{align}
\emph{and consequently}
$\norm{\widehat{\mathcal{S}}_{\theta,k}(s)
-\widehat{\mathcal{F}}_\theta^{\,k}(s)}
\le\delta_H\Lambda_{k-1}$.

\smallskip
\textup{(iii)} \emph{(Route-to-route form.) For any route
$r=(d_1,\dots,d_J)$ with $|r|=k\le H$, the gap
$\widehat{\mathcal{S}}_{\theta,r}(s)-\widehat{\mathcal{F}}_\theta^{\,k}(s)$
telescopes into adjacent-split atoms of the form~\eqref{eq:atoms},
transported by powers of the unit head, and}
\[
\norm{\widehat{\mathcal{S}}_{\theta,r}(s)
-\widehat{\mathcal{F}}_\theta^{\,k}(s)}\ \le\ \delta_H\Lambda_{k-1};
\]
\emph{consequently any two routes $r,r'$ with $|r|=|r'|=k$
satisfy}
$\norm{\widehat{\mathcal{S}}_{\theta,r}(s)
-\widehat{\mathcal{S}}_{\theta,r'}(s)}\le2\,\delta_H\Lambda_{k-1}$.
\end{lemma}

\begin{proof}
All three parts telescope by exchanging one factor at a time.

\emph{(i) One-step family.} Put
$Q_j:=\widehat{\mathcal{F}}_\theta^{\,k-j}\big(\mathcal{S}_{j}(s)\big)$,
$j=0,\dots,k$, so $Q_0=\widehat{\mathcal{F}}_\theta^{\,k}(s)$ and
$Q_k=u^k$. Peeling one factor from each using
$\widehat{\mathcal{F}}_\theta^{\,k-j}
=\widehat{\mathcal{F}}_\theta^{\,k-1-j}\!\circ\widehat{\mathcal{F}}_\theta$
and $\mathcal{S}_{j+1}=\mathcal{F}\circ\mathcal{S}_{j}$,
\begin{equation}
\label{eq:Qsplit}
Q_j=\widehat{\mathcal{F}}_\theta^{\,k-1-j}
\big(\widehat{\mathcal{F}}_\theta(u^{j})\big),\quad
Q_{j+1}=\widehat{\mathcal{F}}_\theta^{\,k-1-j}\big(\mathcal{F}(u^{j})\big),
\end{equation}
hence $\widehat{\mathcal{F}}_\theta^{\,k}(s)-u^k
=Q_0-Q_k=\sum_{j=0}^{k-1}(Q_j-Q_{j+1})$, which
is~\eqref{eq:tel-alpha}. In~\eqref{eq:Qsplit} the outer map agrees and the
arguments differ by $\alpha_j$, evaluated at $u^j\in K$ by invariance of
$K$ under $\mathcal{F}$; that map is $k{-}1{-}j$ copies of
$\widehat{\mathcal{F}}_\theta$, each $L$-Lipschitz on $K$ and each keeping
its argument in $K$ by forward invariance, hence
$L^{\,k-1-j}$-Lipschitz. So
$\norm{Q_j-Q_{j+1}}\le L^{\,k-1-j}\varepsilon$, and summing with
$i=k{-}1{-}j$ gives
$\varepsilon\sum_{i=0}^{k-1}L^{i}=\varepsilon\Lambda_k$.

\emph{(ii) Defect family.} Put
$P_j:=\widehat{\mathcal{F}}_\theta^{\,j}
\big(\widehat{\mathcal{S}}_{\theta,k-j}(s)\big)$,
$j=0,\dots,k$, so $P_0=\widehat{\mathcal{S}}_{\theta,k}(s)$ and, by
$\widehat{\mathcal{S}}_{\theta,0}=\mathrm{Id}$,
$P_k=\widehat{\mathcal{F}}_\theta^{\,k}(s)$. By
$\widehat{\mathcal{F}}_\theta^{\,j+1}
=\widehat{\mathcal{F}}_\theta^{\,j}\!\circ\widehat{\mathcal{F}}_\theta$,
\begin{equation}
\label{eq:Psplit}
P_j=\widehat{\mathcal{F}}_\theta^{\,j}
\big(\widehat{\mathcal{S}}_{\theta,k-j}(s)\big),\quad
P_{j+1}=\widehat{\mathcal{F}}_\theta^{\,j}\Big(\widehat{\mathcal{F}}_\theta
\big(\widehat{\mathcal{S}}_{\theta,k-j-1}(s)\big)\Big),
\end{equation}
hence
$\widehat{\mathcal{S}}_{\theta,k}(s)-\widehat{\mathcal{F}}_\theta^{\,k}(s)
=\sum_{j=0}^{k-1}(P_j-P_{j+1})$, which is~\eqref{eq:tel-beta} after the
substitution $\ell=k-j$. The arguments in~\eqref{eq:Psplit} differ by
$\beta_{k-j}$, an instance of the defect in~Eq.~(5) at
$k-j\le H$, so $\norm{\beta_{k-j}}\le\delta_H$; the term $j=k-1$ vanishes
as $\beta_1=0$. The outer map is $L^{\,j}$-Lipschitz, giving
$\sum_{\ell=2}^{k}L^{\,k-\ell}\norm{\beta_\ell}
\le\delta_H\sum_{i=0}^{k-2}L^{i}=\delta_H\Lambda_{k-1}$.

\emph{(iii) Route-to-route form.} Induct on the number of jumps $J$. For
$J=1$ the route is the direct head $(k)$ and the claim is part (ii). For
$J\ge2$ write $p:=(d_1,\dots,d_{J-1})$ for the prefix,
$x:=\widehat{\mathcal{S}}_{\theta,p}(s)\in K$ (forward invariance of $K$
under each learned factor), and insert
$\widehat{\mathcal{F}}_\theta^{\,d_J}(x)$:
\begin{align*}
\widehat{\mathcal{S}}_{\theta,r}(s)
-\widehat{\mathcal{F}}_\theta^{\,k}(s)
&=\Big[\widehat{\mathcal{S}}_{\theta,d_J}(x)
-\widehat{\mathcal{F}}_\theta^{\,d_J}(x)\Big]\\
&\quad+\Big[\widehat{\mathcal{F}}_\theta^{\,d_J}(x)
-\widehat{\mathcal{F}}_\theta^{\,d_J}
\big(\widehat{\mathcal{F}}_\theta^{\,k-d_J}(s)\big)\Big].
\end{align*}
The first bracket is part (ii) launched at $x\in K$ with horizon
$d_J\le H$, contributing transported atoms of total weight at most
$\delta_H\Lambda_{d_J-1}$. The second bracket is the
$L^{d_J}$-Lipschitz unit iterate applied to the prefix gap
$\widehat{\mathcal{S}}_{\theta,p}(s)
-\widehat{\mathcal{F}}_\theta^{\,k-d_J}(s)$, bounded by
$L^{d_J}\delta_H\Lambda_{k-d_J-1}$ by the inductive hypothesis. The
weights splice below $\Lambda_{k-1}$,
\[
\Lambda_{d_J-1}+L^{d_J}\Lambda_{k-d_J-1}
=\Lambda_{k-1}-L^{\,d_J-1}\ \le\ \Lambda_{k-1},
\]
since the two index ranges $\{0,\dots,d_J{-}2\}$ and
$\{d_J,\dots,k{-}2\}$ omit exactly $j=d_J{-}1$. The two-route claim
follows by the triangle inequality through
$\widehat{\mathcal{F}}_\theta^{\,k}(s)$.
\end{proof}

\begin{proof}[Proof of Theorem~1]
Take norms in~\eqref{eq:insertion}, apply the triangle inequality, and
bound the two resulting gaps by Lemma~\ref{lem:atomic}(i)--(ii).
\end{proof}

The weights are visible at $k=3$: the chain
$\widehat{\mathcal{F}}_\theta^{\,3}(s)\to
\widehat{\mathcal{F}}_\theta^{\,2}(u^1)\to
\widehat{\mathcal{F}}_\theta(u^2)\to u^3$ injects
$\alpha_0,\alpha_1,\alpha_2$ at weights $L^2,L,1$, and
$\widehat{\mathcal{S}}_{\theta,3}(s)\to
\widehat{\mathcal{F}}_\theta\big(\widehat{\mathcal{S}}_{\theta,2}(s)\big)\to
\widehat{\mathcal{F}}_\theta^{\,3}(s)$ injects $\beta_3,\beta_2$ at
weights $1,L$. For $L>1$ the defect of the shortest jump is therefore
amplified most; at $L=1$ all weights coincide, and for $L<1$ the ordering
reverses.

\subsection{Proofs of the Independence Lemma and the Degeneracy
Proposition}
\label{app:pf-independence}

\noindent\textbf{Lemma~1 (independence, main text).}
\emph{For every $M>0$ and $H\ge2$ there are families satisfying
\textup{(A1)} with \textup{(i)} $\varepsilon=0$ and $\delta_H\ge M$, and
\textup{(ii)} $\delta_H=0$ and $\varepsilon\ge M$: an exact unit head with
an offset depth-$2$ head realizes \textup{(i)}, and the contracting family
realizes \textup{(ii)}.}

\smallskip
\noindent\textbf{Proposition~1 (self-consistency is
not a surrogate, main text).} \emph{Let $\mathcal C$ be any functional of
the learned family vanishing whenever the family is exactly
self-consistent on $K$. Then for every $M>0$ there is a family satisfying
\textup{(A1)} with $\mathcal C=0$ and $\varepsilon\ge M$; consequently no
$\varphi$ with $\varphi(0)<\infty$ satisfies
$\varepsilon\le\varphi(\mathcal C)$, nor
$\gamma_k\le\varphi(\mathcal C)$ for any $k\le H$.}

\smallskip
Both use the \emph{contracting family} of Section~3: for a
fixed $c\in\mathcal X$ and $\varrho\in(0,1)$,
\begin{equation}
\label{eq:contracting}
\widehat{\mathcal{S}}_{\theta,k}(u):=c+\varrho^{k}(u-c),
\qquad 0\le k\le H,
\end{equation}
whose unit head is $\widehat{\mathcal{F}}_\theta(u)=c+\varrho(u-c)$. It
composes exactly,
\begin{equation}
\label{eq:contracting-exact}
\widehat{\mathcal{S}}_{\theta,b}
\big(\widehat{\mathcal{S}}_{\theta,a}(u)\big)
=c+\varrho^{b}\big(\varrho^{a}(u-c)\big)
=\widehat{\mathcal{S}}_{\theta,a+b}(u),
\end{equation}
for all $a+b\le H$, and $\widehat{\mathcal{S}}_{\theta,0}=\mathrm{Id}$.
Section~3 writes $\lambda$ for the contraction factor; we
write $\varrho$ here to avoid collision with the loss weights
$\lambda_{\text{data}},\lambda_{\text{anc}},\lambda_{\text{phy}}$ of
Section~4. Being $\varrho$-Lipschitz with $\varrho<1$, it
satisfies (A1) for \emph{every} admissible $L$, including $L<1$; the
constructions below are therefore not artifacts of an expansive regime. Both constructions are
existential in the dynamics as well as in the learned family: the
statements assert that (A1) alone cannot exclude them.

\begin{proof}[Proof of Lemma~1]
\textbf{(i)} Fix any flow $\mathcal{F}$ that is $L$-Lipschitz on
$K=\mathcal X$; the identity flow of $\partial_t u=0$ suffices. Fix
$\norm{w}=M$ and set
$\widehat{\mathcal{S}}_{\theta,1}:=\mathcal{F}$,
$\widehat{\mathcal{S}}_{\theta,2}:=\mathcal{S}_2+w$, and
$\widehat{\mathcal{S}}_{\theta,k}:=\mathcal{S}_k$ for
$3\le k\le H$. The unit head is exact, so $\alpha_j=0$ for all $j$ and
$\varepsilon=0$, while
\[
\beta_2=\widehat{\mathcal{S}}_{\theta,2}(s)
-\widehat{\mathcal{F}}_\theta\big(\widehat{\mathcal{S}}_{\theta,1}(s)\big)
=\big(\mathcal{S}_2(s)+w\big)-\mathcal{F}(\mathcal{F}(s))=w,
\]
giving $\delta_H\ge M$. (A1) holds since
$\widehat{\mathcal{F}}_\theta=\mathcal{F}$ is $L$-Lipschitz on $K$ by the
choice of flow and $K=\mathcal X$ is invariant under both families. The
construction does not need to break regularity of the multi-step heads: a
constant offset preserves Lipschitz constants, so
$\widehat{\mathcal{S}}_{\theta,2}$ is
$\mathrm{Lip}(\mathcal{S}_2)$-Lipschitz. What it exploits is that (A1),
and one-step supervision, constrain the unit head alone.

\textbf{(ii)} Take the contracting family~\eqref{eq:contracting} on
$K=\mathcal X$. By \eqref{eq:contracting-exact} every adjacent split is
exact, so $\delta_H=0$. Fix $s_0\in K$ and choose
\[
\norm{c}\ \ge\
\frac{M+\norm{\varrho s_0-\mathcal{F}(s_0)}}{1-\varrho};
\]
then, since
$\widehat{\mathcal{F}}_\theta(s_0)-\mathcal{F}(s_0)
=(1-\varrho)c+\varrho s_0-\mathcal{F}(s_0)$,
\[
\varepsilon\ \ge\ (1-\varrho)\norm{c}
-\norm{\varrho s_0-\mathcal{F}(s_0)}\ \ge\ M .
\]
(A1) holds for any $L\ge\varrho$.
\end{proof}

\begin{proof}[Proof of Proposition~1]
The contracting family witnesses the claim for every $\mathcal C$ at once.
By~\eqref{eq:contracting-exact} it is exactly self-consistent at every
admissible split, so it lies in the zero set of every functional
$\mathcal C$ that vanishes on self-consistent families, simultaneously and
for every such $\mathcal C$, while $\varepsilon\ge M$ by the display
above. Since $M>0$ was arbitrary, no such $\mathcal C$ can upper-bound
$\varepsilon$. For the rollout error, $\gamma_1=\varepsilon$ at the point
realizing the display and, for $k\ge2$, evaluation at the fixed $s_0$ of
the previous proof gives
\begin{align*}
\gamma_k(s_0)
&=\norm{(1-\varrho^{k})c+\varrho^{k}s_0-\mathcal{S}_k(s_0)}\\
&\ge\ (1-\varrho)\norm{c}\\
&\quad-\norm{\varrho^{k}s_0-\mathcal{S}_k(s_0)},
\end{align*}
using $1-\varrho^{k}\ge1-\varrho$ for $k\ge1$. The subtracted term is a
finite constant of $s_0$ and $k\le H$, so the lower bound is unbounded in
$\norm{c}$, and $\mathcal C$ upper-bounds no $\gamma_k$ with $k\le H$
either. The obstruction is structural: $\mathcal C$ is a function of the
learned family alone and never evaluates $\mathcal{F}$, so no choice of
$\mathcal C$ evades the construction.
\end{proof}

\subsection{Proof of Theorem~2}
\label{app:pf-surrogate}

\noindent\textbf{Theorem~2 (the anchored penalty is a
faithful surrogate, main text).} \emph{Under \textup{(A1)}, with $\eta$ as
in~Eq.~(7): \textup{(i)} $\rho_{r_i}(u)\le\sqrt{T}\,\eta$ for
every route, $u\in K$ and $T\le H$, so the direct query and the unit
composition both lie within $\sqrt{T}\,\eta$ of the truth with no
geometric factor; moreover $\varepsilon\le\eta$ and
$\delta_H\le2\sqrt{H}\,\eta$. \textup{(ii)} Conversely
$\eta\le\varepsilon\Lambda_H+\delta_H\Lambda_{H-1}$.}

\begin{proof}
\emph{(i)} At horizon $T$ the penalty~Eq.~(7) is the mean of the
$T$ squared ladder residuals, and a mean of squares dominates each square:
$\rho_{r_i}(u)^2\le T\,\mathcal R_T(u)\le T\eta^{2}$ for every ladder
route $r_i\in\mathcal{L}_T$, every $u\in K$ and every $T\le H$. The direct
query is the route $i=T$ and the unit composition the route $i=1$, both
members of $\mathcal{L}_T$. At $T=1$ the single route is
$\norm{\widehat{\mathcal{F}}_\theta(u)-\mathcal{F}(u)}$ and the mean is
that square itself, so $\varepsilon\le\eta$ by~Eq.~(5). For
$2\le k\le H$ the two routes in $\beta_k$ are the ladder pair $(k)$ and
$(k{-}1,1)$, the members $i=k$ and $i=k{-}1$ of $\mathcal{L}_k$, sharing
the anchor $\mathcal{S}_{k}(u)$:
\begin{align*}
\norm{\beta_k(u)}
&=\norm{\widehat{\mathcal{S}}_{\theta,k}(u)
-\widehat{\mathcal{F}}_\theta\big(\widehat{\mathcal{S}}_{\theta,k-1}(u)\big)}\\
&\le \rho_{(k)}(u)+\rho_{(k-1,1)}(u)\le2\sqrt{k}\,\eta
\le2\sqrt{H}\,\eta ,
\end{align*}
and the supremum over $u$ and maximum over $k$ give
$\delta_H\le2\sqrt{H}\,\eta$ by~Eq.~(5).

\emph{(ii)} We bound each ladder residual by the telescoping argument of
Lemma~\ref{lem:atomic} re-based at the endpoint of the jump. (The same
bound for an arbitrary route follows from Lemma~\ref{lem:atomic}(i) and
(iii) via
$\rho_r\le\varepsilon\Lambda_{|r|}+\delta_H\Lambda_{|r|-1}$; only
the ladder is needed here, since~Eq.~(7) averages over it.) Fix
a ladder route $r_i$ at horizon $T$ and insert
$\widehat{\mathcal{F}}_\theta^{\,T-i}\big(\mathcal{S}_{i}(u)\big)$:
\begin{align*}
\rho_{r_i}(u)\le{}&
\underbrace{\norm{
\widehat{\mathcal{F}}_\theta^{\,T-i}\big(\widehat{\mathcal{S}}_{\theta,i}(u)\big)
-\widehat{\mathcal{F}}_\theta^{\,T-i}\big(\mathcal{S}_{i}(u)\big)}}
_{\le\,L^{T-i}\norm{\widehat{\mathcal{S}}_{\theta,i}(u)-\mathcal{S}_{i}(u)}}\\
&+\underbrace{\norm{
\widehat{\mathcal{F}}_\theta^{\,T-i}\big(\mathcal{S}_{i}(u)\big)
-\mathcal{S}_{T-i}\big(\mathcal{S}_{i}(u)\big)}}
_{\le\,\varepsilon\Lambda_{T-i}} ,
\end{align*}
the first by $L$-Lipschitzness of $\widehat{\mathcal{F}}_\theta$ on $K$
with forward invariance, the second by Lemma~\ref{lem:atomic}(i) started
at $\mathcal{S}_{i}(u)\in K$, using autonomy to shift the origin.
Theorem~1 at horizon $i$ bounds the remaining factor,
$\norm{\widehat{\mathcal{S}}_{\theta,i}(u)-\mathcal{S}_{i}(u)}
\le\varepsilon\Lambda_i+\delta_H\Lambda_{i-1}$, and the geometric sums
splice exactly:
\begin{align*}
\rho_{r_i}(u)&\le
\varepsilon\big(L^{T-i}\Lambda_i+\Lambda_{T-i}\big)
+\delta_H L^{T-i}\Lambda_{i-1}\\
&= \varepsilon\Lambda_T+\delta_H L^{T-i}\Lambda_{i-1}
\ \le\ \varepsilon\Lambda_T+\delta_H\Lambda_{T-1}.
\end{align*}
Hence
$\mathcal R_T(u)=\tfrac1T\sum_{r_i\in\mathcal{L}_T}\rho_{r_i}(u)^2
\le\max_i\rho_{r_i}(u)^2
\le(\varepsilon\Lambda_T+\delta_H\Lambda_{T-1})^2$ for every $u\in K$ and
$T\le H$; take square roots, the supremum over $u$, and the maximum over
$T$, using that $\Lambda_T$ is nondecreasing in $T$, to obtain
$\eta\le\varepsilon\Lambda_H+\delta_H\Lambda_{H-1}$.
\end{proof}

\subsection{Exact Consistency at Zero Loss}
\label{app:exact}

The main text records only that the anchored penalty is safe to minimize;
the following makes the endpoint of that minimization precise. Neither
this corollary nor Proposition~\ref{prop:depth} below is used in the main
text; both are recorded here because they settle questions the main
argument raises but does not need.

\begin{corollary}[Zero loss forces exact consistency on the training
horizon]
\label{cor:exact}
If $\mathcal R_T(u)=0$ for all $u\in K$ and $1\le T\le H$, then
$\widehat{\mathcal{S}}_{\theta,k}=\mathcal{S}_{k}$ on $K$ for every
$k\le H$, hence $\varepsilon=0$ and $\delta_H=0$ exactly: within the
training horizon the anchored minimizer is not approximately consistent
but consistent.
\end{corollary}

\begin{proof}
Zero mean of nonnegative summands forces each summand to vanish, so
$\widehat{\mathcal{S}}_{\theta,r}(u)=\mathcal{S}_{T}(u)$ for every ladder
route $r\in\mathcal{L}_T$, every $u\in K$ and every $T\le H$. The direct
route $(T)$, the member $i=T$ of the ladder, gives
$\widehat{\mathcal{S}}_{\theta,T}=\mathcal{S}_{T}$ on $K$ for every
$T\le H$. Since $\varepsilon$ and $\delta_H$ are both suprema of
quantities that vanish under this identity, $\varepsilon=0$ and
$\delta_H=0$ exactly.
\end{proof}

\subsection{Tightness of the Factor Two}
\label{app:tightness}

\begin{proposition}[The pairwise factor $2$ is attained at every positive
loss level]
\label{prop:tightness}
For every $\nu>0$ there is a family satisfying \textup{(A1)} with
$L=1$ whose max-route level is $\eta_{\max}=\nu$ and whose defect
satisfies $\delta_H\ge2\nu$. Since $\delta_H\le2\eta_{\max}$ holds in
general (the pair bound in the proof of
Theorem~2\textup{(i)} with the maximum in place of the
mean), the factor $2$ cannot be sharpened at any positive loss level. For
the averaged level~Eq.~(7) the same construction at $k=H$
attains $\delta_H=\sqrt{2H}\,\eta$, so the $\sqrt{H}$ rate of
Theorem~2\textup{(i)} is attained up to the constant
$\sqrt{2}$: the rate reflects the averaging over the ladder, not slack in
the argument.
\end{proposition}

\begin{proof}
Take $\mathcal{F}=\mathrm{id}$, the flow of $\partial_t u=0$. For $H\ge3$
take the unit head exact and, for a fixed $3\le k\le H$, set
\[
\widehat{\mathcal{S}}_{\theta,k}:=\mathrm{id}+\nu v,\qquad
\widehat{\mathcal{S}}_{\theta,k-1}:=\mathrm{id}-\nu v,
\qquad \norm{v}=1,
\]
with all other heads exact. A route touching neither perturbed head is
exact; a route through $\widehat{\mathcal{S}}_{\theta,k}$ or
$\widehat{\mathcal{S}}_{\theta,k-1}$ sits at distance exactly $\nu$ from
its anchor, since the exact unit head transports the offset unchanged.
Hence $\eta_{\max}=\nu$, while
\[
\beta_k=\widehat{\mathcal{S}}_{\theta,k}(u)
-\widehat{\mathcal{F}}_\theta\big(\widehat{\mathcal{S}}_{\theta,k-1}(u)\big)
=(u+\nu v)-(u-\nu v)=2\nu v ,
\]
so $\delta_H\ge2\nu=2\eta_{\max}\ge2\eta$. For $H=2$ the same conclusion
holds with $\widehat{\mathcal{F}}_\theta(u):=u-\tfrac{\nu}{2}v$ and
$\widehat{\mathcal{S}}_{\theta,2}(u):=u+\nu v$: the route errors are
$\tfrac{\nu}{2}$, $\nu$, and $\nu$, so again $\eta_{\max}=\nu$, and
$\beta_2=2\nu v$.

For the averaged claim take $k=H$ in the first construction. The only
ladder routes with nonzero residual are $i=H$ and $i=H{-}1$ at horizon
$T=H$ and $i=H{-}1$ at horizon $T=H{-}1$, each at residual $\nu$, so
$\mathcal R_H=2\nu^2/H$ and $\mathcal R_{H-1}=\nu^2/(H{-}1)\le\mathcal
R_H$ for $H\ge2$. Hence $\eta=\nu\sqrt{2/H}$ and
$\delta_H=2\nu=\sqrt{2H}\,\eta$.
\end{proof}

Two scope notes. First, the family above is built from the identity and
from translations, all $1$-Lipschitz, so it satisfies (A1) exactly for
$L\ge1$ and the tightness claim is asserted in that regime. This is the
regime in which the bound is of interest: for $L<1$ the geometric factors
of Theorem~1 are already bounded uniformly in the horizon
(Appendix~\ref{app:regime}). Second, the mechanism is that the anchor pins
each route's \emph{distance} to the truth and not the routes' orientation
relative to one another, so two routes at residual $\nu$ may sit on
opposite sides of it. The factor is not attained in the limit $\nu\to0$,
where Corollary~\ref{cor:exact} applies instead.

\subsection{Regime Dependence of the Bound}
\label{app:regime}

\begin{remark}[What the bound predicts, and what we measure]
\label{rem:regime}
The comparison between Theorem~1 and
Theorem~2\textup{(i)} depends on $L$. For $L\ge1$
anchoring replaces geometric growth in the horizon by $\sqrt{H}$; for
$L<1$ the geometric sum is already bounded uniformly in the horizon, so
the \emph{bound} has nothing left for the anchor to repair. Classifying
the autonomous tasks by their governing equations rather than by a
measured constant (Appendix~C), the measurements of Section~6 are
consistent with this partition: the gains are large on the expansive
problems (Burgers-1D, CFD-1D), whose baselines diverge or destabilize
across seeds while the anchored variants remain bounded, and smallest on
NS-2D and DR-2D, whose governing equations are dissipative and where the
main text attributes the remaining separation on NS-2D chiefly to seed
stability. The large gains outside that ordering are DS-1D, which is
boundary-driven and outside the autonomous analysis, and Adv-1D, whose
true flow preserves the norm; on both the baseline failure is
convergence to a stable wrong attractor
(Appendix~\ref{app:failure-modes}), a mode $L$ cannot express, since $L$
bounds sensitivity to perturbations and says nothing about which fixed
point the learned family selects. The bound is therefore conservative
outside the expansive regime, not descriptive of it.
\end{remark}

For $L>1$, $\Lambda_k=(L^{k}-1)/(L-1)\sim L^{k}/(L-1)$, so
Theorem~1 grows geometrically in $k$ while
Theorem~2(i) gives $\sqrt{T}\,\eta\le\sqrt{H}\,\eta$ at
every horizon $T\le H$; anchoring wins increasingly as the horizon grows.
For $L=1$, $\Lambda_k=k$, and the two-term bound is $O(k)$ against
$O(\sqrt{H})$. For $L<1$, $\Lambda_k\to1/(1-L)$, so
$\varepsilon\Lambda_H+\delta_H\Lambda_{H-1}$ is already bounded uniformly
in $H$ and one-step error does not compound in the bound. Comparing the
two directly, $\sqrt{H}\,\eta$ exceeds $\varepsilon/(1-L)$ once
\[
H\ \gtrsim\ \Big(\frac{\varepsilon}{(1-L)\,\eta}\Big)^{2},
\]
so for $\varepsilon\approx\eta$ the averaged form becomes the weaker bound
once $H\gtrsim(1-L)^{-2}$. The $\eta_{\max}$ form of
Proposition~\ref{prop:tightness} has no such crossover, since its bound
$2\eta_{\max}$ carries no horizon factor; it is the averaging
in~Eq.~(7), not the anchoring itself, that produces the
crossover.

Which regime a given problem falls in is not settled by the standard
estimate. A two-sided Gronwall argument through a Lipschitz constant
$L_f\ge0$ of the generator yields a factor $e^{L_f}$ and so can never
certify a value below $1$. The sharp one-sided estimate replaces $L_f$ by
the logarithmic norm $\mu$, the one-sided Lipschitz constant of the
generator, giving
$\norm{\mathcal{S}_k(u_1)-\mathcal{S}_k(u_2)}\le e^{\mu k}\norm{u_1-u_2}$
with the step size absorbed into $\mu$, and $\mu<0$ for dissipative
dynamics such as diffusion-dominated PDEs. These estimates bound the
Lipschitz constant of the \emph{true} flow, whereas (A1) posits one for
the \emph{learned} unit head; we use the former only as an indicator of
which regime the latter is likely to occupy. Under that reading both
regimes occur across a benchmark spanning advection-, reaction-, and
diffusion-dominated equations.

\subsection{Predicted Inputs, Recorded Targets}
\label{app:signal}

The three available training signals differ in where the operator is
evaluated and what the result is scored against. One-step supervision uses
a recorded input and a recorded target. An unanchored consistency penalty
uses a model-generated input and a model-generated target, which is why it
is minimized by families that never consult the equation, such as the
contracting family of Lemma~1(ii): both endpoints
being self-generated, the penalty cannot see whether the common value they
agree on is correct. Every intermediate route of the anchored
penalty~Eq.~(7) evaluates the operator at a \emph{predicted}
state $\widehat{\mathcal{S}}_{\theta,i}(u)$ and scores the result against
the \emph{recorded} $\mathcal{S}_{T}(u)$, the one combination the other
two signals do not form. This is also what the supremum in
$\varepsilon=\sup_{u\in K}\norm{\cdot}$ demands: $K$ is forward-invariant,
so by (A1) it contains the states a rollout actually visits, whereas a
loss evaluated only at states drawn from recorded trajectories controls
the unit head on the data manifold and says nothing about states reached
only through composition.

\subsection{The Re-Based Law for Fixed-Step Operators}
\label{app:fixedstep}

Remark~1 of the main text records that for a fixed-step
operator, with
$\widehat{\mathcal{S}}_{\theta,k}=\widehat{\mathcal{F}}_\theta^{\,k}$,
self-consistency holds by construction, so a penalty retains content only
once it is re-based at observed states. Two claims stand behind that: the
re-based residuals control every re-based disagreement, and unlike a
route-to-route comparison they are not degenerate.

For the first, let $u^0$, $u^a$, $u^{a+b}$ be recorded states. The
triangle inequality at $u^{a+b}$ gives
\begin{align*}
\norm{\widehat{\mathcal{F}}_\theta^{\,a+b}(u^0)
-\widehat{\mathcal{F}}_\theta^{\,b}(u^a)}
&\ \le\
\norm{\widehat{\mathcal{F}}_\theta^{\,a+b}(u^0)-u^{a+b}}\\
&\quad+\norm{\widehat{\mathcal{F}}_\theta^{\,b}(u^a)-u^{a+b}},
\end{align*}
and each term on the right is a route residual $\rho_r$
of~Eq.~(6) launched at an observed state, using autonomy to shift
the origin to $u^a$. It is these residuals, not the disagreement itself,
that the hybrid anchor of Section~4 minimizes.

For the second, the re-based disagreement involves the data: for the
contracting family~\eqref{eq:contracting} it equals
\[
\norm{\widehat{\mathcal{F}}_\theta^{\,a+b}(u^0)
-\widehat{\mathcal{F}}_\theta^{\,b}(u^a)}
=\varrho^{b}\norm{\varrho^{a}(u^0-c)-(u^a-c)},
\]
which vanishes only if the recorded trajectory is itself that contraction,
so the degeneracy of Proposition~1 does not apply to
it. We do not claim the converse control, that small re-based disagreement
alone bounds $\varepsilon$; the anchored residuals remain the primitive
quantity, and the flow residual of the hybrid anchor supplies the
generator-level signal at states between the recorded snapshots.

\subsection{Anchoring the Deployment Route Itself}
\label{app:depth}

Section~3.2 anchors short training patterns of
horizon at most $H$. The same mechanism applies directly to the deployment
route. Write $\Lambda_q(\sigma):=\sum_{p=0}^{q-1}\sigma^{\,p}$, so that
$\Lambda_k=\Lambda_k(L)$ in the notation of Theorem~1.

\begin{proposition}[Depth removes amplification]
\label{prop:depth}
Let the deployment route $r$ of horizon $k$ be the concatenation of
sub-routes $r_1,\dots,r_q$, so that
$\widehat{\mathcal{S}}_{\theta,r}
=\widehat{\mathcal{S}}_{\theta,r_q}\!\circ\cdots\circ
\widehat{\mathcal{S}}_{\theta,r_1}$. Suppose each
$\widehat{\mathcal{S}}_{\theta,r_p}$ is $\sigma$-Lipschitz on $K$ and
anchored, $\sup_{u\in K}\rho_{r_p}(u)\le\eta$. Then
\[
\sup_{u\in K}\rho_r(u)\ \le\ \eta\,\Lambda_q(\sigma).
\]
In particular $q=1$ whenever $r$ is itself anchored, and the bound is
$\eta$ with no amplification.
\end{proposition}

\begin{proof}
Let $n_p:=|r_1|+\cdots+|r_p|$, so $n_0=0$ and $n_q=k$, and put
$E_p:=\sup_{u\in K}\norm{
\widehat{\mathcal{S}}_{\theta,r_p}\!\cdots
\widehat{\mathcal{S}}_{\theta,r_1}(u)-\mathcal{S}_{n_p}(u)}$, so $E_0=0$.
Inserting
$\widehat{\mathcal{S}}_{\theta,r_p}\big(\mathcal{S}_{n_{p-1}}(u)\big)$,
\begin{align*}
E_p&\le\sup_{u}\norm{
\widehat{\mathcal{S}}_{\theta,r_p}\big(
\widehat{\mathcal{S}}_{\theta,r_{p-1}}\!\cdots
\widehat{\mathcal{S}}_{\theta,r_1}(u)\big)
-\widehat{\mathcal{S}}_{\theta,r_p}\big(\mathcal{S}_{n_{p-1}}(u)\big)}\\
&\qquad+\sup_{u}\norm{
\widehat{\mathcal{S}}_{\theta,r_p}\big(\mathcal{S}_{n_{p-1}}(u)\big)
-\mathcal{S}_{n_p}(u)}\\
&\le\ \sigma E_{p-1}+\eta ,
\end{align*}
the second supremum being $\sup_u\rho_{r_p}(u)$, available because
$\mathcal{S}_{n_{p-1}}(u)\in K$ and, by autonomy, the anchor for $r_p$ may
be taken to start there. Iterating from $E_0=0$ gives
$E_q\le\eta\,\Lambda_q(\sigma)$.
\end{proof}

\begin{remark}[What depth buys and what it costs]
\label{rem:depth}
The exponent counts the anchored blocks needed to tile the deployment
route, not the individual steps: each anchored block collapses into a
single $\eta$, and long jumps help precisely because they reduce $q$. Two
limits bound the design. At depth one only the direct routes and the
one-step fit are anchored, so $q=k$ and the bound degenerates to
Theorem~1 with its full geometric factor. At depth $k$ the
unit route $(1^k)$ is itself anchored, $q=1$, and the bound is $\eta$; but
the objective has then become fully unrolled training, costing $k$
sequential passes with backpropagation through all of them. Depth
interpolates between one-step supervision and unrolled rollout, and
Proposition~\ref{prop:depth} prices the interpolation. Note the limit is
$\eta$, the attained training level, not zero, and that $\sigma$ is the
Lipschitz constant of a composed block, not $L$.
\end{remark}

\subsection{Scope of the Guarantees}
\label{app:scope}

Five caveats bound the claims of Section~3.

First, the quantities (5) and (7) are
worst-case suprema whereas training minimizes an empirical mean square
over sampled states and routes; the theorems describe what the loss
optimizes toward, not a generalization guarantee, and whether the anchored
objective attains a comparable level $\eta$ without costing one-step
accuracy is the empirical question Section~6 measures.
An empirical counterpart of the defect is
\begin{equation}
\label{eq:empirical-defect}
S_\theta=\E_{u,k}\norm{\widehat{\mathcal{S}}_{\theta,k}(u)
-\widehat{\mathcal{F}}_\theta\big(\widehat{\mathcal{S}}_{\theta,k-1}(u)\big)}
\ \le\ \delta_H ,
\end{equation}
an expectation against a supremum.

In the same spirit, Corollary~\ref{cor:exact} at the empirical level
forces $\widehat{\mathcal{S}}_{\theta,T}=\mathcal{S}_{T}$ only at the
anchored states; its extension to all of $K$ is exactly the
generalization step the worst-case reading elides.

Second, the bounds hold for $k\le H$, the labeled horizon. Beyond it the
multi-step heads are unconstrained, and defects at horizons exceeding $H$
can be made arbitrarily large while every bound stated for $k\le H$ is
unaffected, so extending control requires block deployment
(Proposition~\ref{prop:depth}) or a residual signal past the labels, which
is the role of the flow residual in the hybrid anchor
(Remark~1, Appendix~\ref{app:fixedstep}).

Third, tightness is per term: Lemma~1 shows each
source is individually unavoidable and Proposition~\ref{prop:tightness}
shows the pairwise constant $2$ is attained, but we claim no matching
lower bound on the sum
$\varepsilon\Lambda_k+\delta_H\Lambda_{k-1}$.

Fourth, the bounds cover the data anchor; the flow residual of
Section~4 is outside their scope, and
Appendix~\ref{app:method-consistency} supplies its separate consistency
argument.

Fifth, the theorems describe the minimizers of the objective, not the
trajectory of any particular optimizer. For a fixed-step operator, the
composition defect vanishes by construction
(Remark~1), and the anchored penalty's content is the
route residual at observed anchors; the implementation reported in
Section~6 detaches each step of a route, so the endpoint gradient reaches
only the final step (Appendix~B) and acts on the unit head at the states
the rollout reaches rather than on the composed map jointly. What then
separates the objective from the pushforward trick is not the gradient
path but the anchor target and the multiple launches.
Appendix~\ref{app:signal} argues that the evaluation point is what
distinguishes the anchored signal, and truncation preserves it; what
truncation gives up is joint optimization across the composition. The
step-conditioned objective is not truncated and differentiates through
the full route.


\section{Method Details}
\label{app:method}

This section gives the details deferred from \MTmethod: how the routes are
built for each anchor, how the loss weights are set and scheduled, why the
physics residual is applied one step at a time, and how it is computed. It
closes with the gradient and memory scheme and the cost of each anchor.

Per-task training configuration, meaning learning rates, batch sizes,
epoch budgets, architectures, seeds, and compute, is in
Appendix~C.

\paragraph{The two anchors.}
The data anchor and the hybrid anchor share the loss template of
\MTeqanch\ but are not interchangeable: they apply to different operator
classes, enforce the semigroup law in different ways, and differ in how
routes are built and how far the gradient reaches. The term weights are
configuration; departures from the common settings are recorded in
Appendix~C.
Table~\ref{tab:method-anchors} summarizes the differences.

\begin{table}[t]
\centering
\small
\begin{tabular}{@{}lll@{}}
\toprule
 & Data anchor & Hybrid anchor \\
\midrule
Operator      & step-conditioned & fixed-step \\
Semigroup law & self-composition & re-launch from data \\
Routes from   & splitting the window & restarting in the window \\
Route count $R$ & $J$            & $\abs{A}$ \\
Endpoint term & yes              & yes \\
Spread weight & $0.1$            & $0$ \\
Physics weight & $0$             & per cell \\
Gradient      & full route       & one step \\
\bottomrule
\end{tabular}
\caption{The two anchors. Routes and gradient scope differ structurally;
the loss terms are shared, with per-cell weights set in the released
configuration.}
\label{tab:method-anchors}
\end{table}

\subsection{Building the Routes}
\label{app:method-routes}

A training window supplies a start $u^{n}$ and a target $u^{n+T}$, with
$T$ the labeled horizon, and both are recorded points on the true
trajectory: $u^{n+k}=\mathcal{S}_{k}(u^{n})$. We take the theory's horizon
cap $H$ equal to $T$. A route is one way of
getting from the start to the target using the learned operator, and its
residual (\MTeqroute) is the distance between where the route lands and
the recorded target.

Both anchors come from the same identity. The true solution operator
satisfies the semigroup law
\begin{equation}
\label{eq:sg-true}
\mathcal{S}_{a+b}=\mathcal{S}_{b}\circ\mathcal{S}_{a} ,
\end{equation}
and we ask the learned family to satisfy it too. The important choice is
which side stays true. Replacing every factor with a learned one gives a
condition on the learned family alone, which \MTpropdeg\ shows is
degenerate: a family can satisfy it exactly while being
arbitrarily far from the dynamics, because nothing in the condition ever
consults the equation. We therefore keep the left side recorded and
replace only the right, so each route is scored against data rather than
against another route. The two anchors differ in how much of the right
side is replaced, and that is forced by the operator class.

\paragraph{Data anchor.}
A step-conditioned operator predicts a jump of any length, so both factors
on the right can be learned:
\begin{equation}
\label{eq:sg-data}
\mathcal{S}_{a+b}(u)\ \approx\
\widehat{\mathcal{S}}_{\theta,b}
\big(\widehat{\mathcal{S}}_{\theta,a}(u)\big).
\end{equation}
The left side is recorded and the right side is entirely the model.
Extending this to a split of the horizon into $q$ consecutive jumps
$(d_1,\dots,d_q)$ with $\sum_i d_i=T$ gives the route condition
\begin{equation}
\label{eq:route-data-app}
u^{n+T}\ \approx\ \widehat{\mathcal{S}}_{\theta,d_q}\!\circ\cdots\circ
\widehat{\mathcal{S}}_{\theta,d_1}(u^{n}) ,
\end{equation}
and a route is one such split. Every split of the same window must land on
the same recorded target, which is what makes the long jumps and the short
ones agree.

To draw a route of depth $q$, pick $q{-}1$ of the $T{-}1$ intermediate
times in the window, uniformly and without repetition, and take the gaps
between consecutive picks as the jumps. Every one of the
$\binom{T-1}{q-1}$ splits at that depth is equally likely, and the split is
drawn directly rather than by listing all of them. The support of the
sampler at depth $q$ is therefore every split of $T$ into $q$ jumps; in
particular it contains the ladder routes of \MTeqladder\ of depth at most
$J{+}1$.

One route is drawn per depth $q\in\{2,\dots,J{+}1\}$, so a window yields
$R=J$ routes, and a fresh set is drawn at every training step. Depth starts
at $2$ because a depth-one route composes nothing, so it enforces no
semigroup constraint; a jump of length $m\le T{-}1$ is trained wherever $m$
appears in a split, and when it appears first it starts at the
recorded $u^{n}$ and its output is carried to the target by the jumps that
follow. Drawing one route per depth, rather than drawing uniformly from all
$2^{T-1}$ splits, keeps short and long jumps equally represented.

\paragraph{Hybrid anchor.}
A fixed-step operator has only one jump, so the learned composition on the
right of~\eqref{eq:sg-data} collapses:
$\widehat{\mathcal{F}}_\theta^{\,b}\circ\widehat{\mathcal{F}}_\theta^{\,a}
=\widehat{\mathcal{F}}_\theta^{\,a+b}$ holds identically, whatever the
model has learned, so replacing both factors leaves nothing to enforce
(\MTremfixed). The remaining choice is to replace only the outer factor and
keep the inner one recorded:
\begin{equation}
\label{eq:sg-hyb}
\mathcal{S}_{a+b}(u)\ \approx\ \widehat{\mathcal{F}}_\theta^{\,b}
\big(\mathcal{S}_{a}(u)\big).
\end{equation}
Now both the left side and the inner state are data, and only the outer
factor is the model. Since $\mathcal{S}_{a}(u^{n})=u^{n+a}$ is recorded,
every snapshot inside the window is a place the model can be asked to start
from, and the condition reads
\begin{equation}
\label{eq:restart}
u^{n+T}\ \approx\ \widehat{\mathcal{F}}_\theta^{\,T-a}\big(u^{n+a}\big)
\qquad\text{for every }a .
\end{equation}
A route is one such restart. This is the multi-restart construction: the
operator must reach the same target from several different starting
snapshots, each one a point on the true trajectory, so a rollout that has
drifted is corrected against the same endpoint that a shorter, fresher
rollout is held to.

The restarts are the set
\begin{equation}
\label{eq:offsets}
A=\{0,\,a_1,\dots,a_{\abs{A}-1}\},
\end{equation}
where $a=0$ is the window's own initial condition $u^{n}$, always included
so that the full-length rollout is among the routes, and the remaining
restarts are drawn uniformly without repetition from the interior snapshots
$u^{n+1},\dots,u^{n+T-1}$. This gives $R=\abs{A}$ routes, redrawn at every
training step, so the operator sees a distribution of starting points
rather than a fixed schedule. The route starting at $a_r$ takes
$n_r=T-a_r$ steps to reach the target, so routes have unequal lengths.
The multi-step training (MST) control of Appendix~C is the hybrid anchor
with $A=\{0\}$: one launch from the window start, the same truncation, and
otherwise the settings of the corresponding ASG-Hyb cell.

\subsection{Loss Weights and Schedules}
\label{app:method-weights}

\paragraph{Terms.}
The objective has three parts. $\Ldata$ is the one-step fit against the
next recorded snapshot. $\Lanch$ is the anchored penalty of \MTeqanch,
which measures how far each route lands from the recorded target, plus the
spread term of \MTeqspread. $\Lphys$ is the
physics residual, applied only along hybrid routes. Write $\pi_r^{\,k}$ for
that residual (\MTeqphys) evaluated between steps $k$ and $k{+}1$ of route
$r$.

\paragraph{Two normalizations.}
Route length matters for the physics term and not for the endpoint term.
The physics term is a sum of one residual per step, so without correction
the longest route would dominate it for reasons unrelated to the dynamics.
Each route is therefore reduced to the mean of its own residuals, with
weight
\begin{equation}
\label{eq:wr}
w_r=\frac{1}{n_r}=\frac{1}{T-a_r}.
\end{equation}
The endpoint term needs no such weight: a route contributes one endpoint
distance no matter how many steps produced it. Both terms are then averaged
over the $R$ routes:
\begin{align}
\label{eq:reduction}
\Lanch&=\frac{1}{R}\sum_{r}\norm{u^{n+T}-\widehat{u}_r}^2 ,\\
\Lphys&=\frac{1}{R}\sum_{r}w_r\sum_{k}\norm{\pi_r^{\,k}}^2 .
\notag
\end{align}
The first line is the endpoint part of \MTeqanch, with the spread term
written separately below. So $w_r$ is an inner weight on the physics term
only, and $1/R$ is an outer average over routes applied to both.

\paragraph{Spread.}
Keeping every route close to the
recorded target does not by itself keep the routes close to one another,
since routes at equal distance from the target can sit on opposite sides of
it. The spread term of \MTeqspread\ is a regularizer on the disagreement
between route endpoints: a smooth maximum over the pairwise
discrepancies, so the penalty concentrates on the most discrepant pair as
the temperature $\kappa$ decreases. It is part of \MTeqanch\ for both
anchors; in every hybrid run its weight is set to zero
($\lambda_{\mathrm{spr}}=0$), so it is active in the data-anchor runs
only. The temperature $\kappa$ and the per-cell physics weights
$\lambda_{\mathrm{phy}}$ are set in the released configuration files.

\paragraph{Schedules.}
The anchor weight is ramped from zero rather than applied from the first
step, so that the operator has a usable one-step fit before it is asked to
make compositions of that fit agree. Ramp lengths are in
Table~\ref{tab:method-hparams}; the ramp shape is fixed per regime and set
in the released configuration, and one task uses a short data-only phase
first, recorded in Appendix~C.

\begin{table}[t]
\centering
\small
\begin{tabular}{@{}lccccc@{}}
\toprule
Task & $T$ & $J$ & $\abs{A}$ & $\lambda_{\mathrm{anc}}$ & ramp \\
\midrule
Adv-1D     & 8  & 4 & 4 & 0.5 & 30 \\
Burgers-1D & 8  & 4 & 4 & 0.5 & 30 \\
CFD-1D     & 20 & 4 & 4 & 0.5 & 50 \\
NS-2D      & 8  & 4 & 4 & 0.5 & 30 \\
DR-2D      & 20 & 4 & 4 & 0.5 & 30 \\
DS-1D      & 8  & 4 & 4 & 0.5 & 30 \\
\bottomrule
\end{tabular}
\caption{Route and schedule settings. $T$ is the labeled horizon of an
ASG training window, $J$ the number of route depths (data anchor),
$\abs{A}$ the number of restarts (hybrid anchor), and ``ramp'' the
anchor-weight ramp length in epochs.
$\lambda_{\mathrm{data}}=1$ and the data-anchor spread weight is
$0.1$ throughout.}
\label{tab:method-hparams}
\end{table}

\subsection{Why the Residual Uses Single Steps}
\label{app:method-consistency}

\MTmethod\ states without proof that the residual of \MTeqphys\ is
consistent with the generator only across a single step. The reason is the
order of the quadrature. Let $u$ solve $\partial_t u=\Aop(u)$ exactly and
evaluate the residual on the true solution across one step of size $\tau$.
Taylor-expanding about $t$,
\begin{equation}
\label{eq:cn-lte}
\begin{aligned}
u(t{+}\tau)-u(t)
&-\tfrac{\tau}{2}\big(\Aop(u(t))+\Aop(u(t{+}\tau))\big)\\
&=-\tfrac{\tau^{3}}{12}\,\partial_t^{3}u(t)+O(\tau^{4}),
\end{aligned}
\end{equation}
so the true solution is charged $O(\tau^{3})$ per step, which is the
familiar second-order bias once divided by the interval.

Applying the same expression across a jump of $d$ steps changes only the
interval, from $\tau$ to $d\tau$. The charge to the true solution becomes
$O((d\tau)^{3})$, larger by a factor $d^{3}$. A jump version of the
residual would therefore penalize the exact solution more and more as the
jump grows, and minimizing it would push the operator away from the
dynamics. Only single-step routes keep the charge at its floor, which is
why the residual is available to the hybrid anchor's launch routes and not
to the data anchor's jump routes (both of \MTmethod).

\subsection{Computing the Physics Residual}
\label{app:method-quad}

The residual of \MTeqphys\ compares a predicted step against the generator
$\Aop(u)=D(u,f)$, so computing it needs two things: a quadrature in time,
and the spatial derivatives making up $D$, evaluated on a predicted field
rather than a recorded one. This is the only part of the objective that
depends on the spatial discretization; everything else moves tensors that a
standard one-step loop already forms. Which cells activate the residual
is recorded in Appendix~C; its weight is set in the released
configuration, and the settings here apply wherever it is active.

The time quadrature is Crank--Nicolson on every task, second order in the
step.

The spatial side varies. Five of the six tasks are posed on a uniform
periodic grid, so derivatives are taken spectrally and the residual is
band-limited to a fixed number of Fourier modes before the norm. Truncation
keeps the residual from being dominated by high-wavenumber content that the
operator has no reason to resolve and the data does not constrain.

Diffusion--sorption is the exception, since its boundary conditions are not
periodic. A spectral derivative would ring at the boundary jump and charge
the operator for an artifact of the discretization, so derivatives there
use a replicate-padded second-order finite-difference stencil. A band of
cells at each end is dropped from the residual sum, and the residual is
scaled by a fixed reference rather than by the running size of $\Aop$,
which approaches zero as the state flattens over a long rollout.
Table~\ref{tab:method-quad} collects the settings.

One property matters for how the residual is used. It needs no recorded
target at the state where it is evaluated: a label exists only at snapshots
on the true trajectory, but $\Aop$ can be evaluated wherever the model
happens to be. This is what lets the residual act in the interior of a
route, after the rollout has drifted away from the recorded states. Forcing
terms enter as recorded fields on the same grid and are not differentiated.
\begin{table}[t]
\centering
\small
\begin{tabular}{@{}llcc@{}}
\toprule
Task & Derivative & Modes & Boundary \\
\midrule
Adv-1D     & spectral & none & periodic \\
Burgers-1D & spectral & 32   & periodic \\
CFD-1D     & spectral & 16   & periodic \\
NS-2D      & spectral & 16   & periodic \\
DR-2D      & spectral & 20   & periodic \\
DS-1D      & finite difference & none & 64 cells masked \\
\bottomrule
\end{tabular}
\caption{Spatial discretization of the physics residual. The time
quadrature is Crank--Nicolson for every task. ``Modes'' is the number of
Fourier modes retained before the residual norm is taken.}
\label{tab:method-quad}
\end{table}

\subsection{Gradients and Memory}
\label{app:method-memory}

The two anchors differ in how much of a route the gradient reaches, and the
difference is not a tuning choice.

The data anchor differentiates through the whole route. Intermediate
predicted states are kept in the graph, so a route of depth $q$ propagates
gradient through all $q$ jumps and the composed map itself is what is being
optimized, as \MTtheory\ assumes. Memory grows with depth, which the depth
budget $J$ bounds.

The hybrid anchor detaches at every step. Each step takes a detached input,
so the endpoint term's gradient reaches only the last step of the route,
and each physics residual receives gradient through its own step alone.
This is truncated backpropagation with truncation order one.
Memory is then constant in route length, which is what makes routes of up
to $T$ steps affordable. The cost is that the composed map is never
differentiated as a whole. The gain is that the operator is fit at the
states a rollout actually reaches rather than only at recorded states, and
for a fixed-step operator there is no composition defect to differentiate
through in any case (\MTremfixed), so what the penalty controls is the
one-step error along the reachable set.

\subsection{Cost}
\label{app:method-cost}

The two anchors have different complexity, and the difference is which
quantity drives it rather than a constant factor.

A data-anchor route at depth $q$ costs $q$ model calls, so one window costs
$\sum_{q=2}^{J+1}q=J(J{+}3)/2$ calls, which is $O(J^{2})$ and does not
involve $T$. A single jump covers any number of steps at the price of one
call, so cost is set by how finely routes are subdivided and not by how far
they reach.

A hybrid-anchor route starting at $a_r$ costs $T-a_r$ calls, so one window
costs at most $\abs{A}T$ calls, which is $O(\abs{A}T)$. Here the horizon
does appear, because a fixed-step operator can only cover a horizon by
stepping through it, and the physics residual adds one generator
evaluation per step.

The two expressions are not directly comparable, since $J$ and $\abs{A}$
count different things. What matters is the shape: the data anchor pays for
depth and is independent of the horizon, while the hybrid anchor pays for
the horizon. Only the second grows as the training window is lengthened.
Memory behaves the same way: it is flat in route length for the hybrid
anchor and grows with depth for the data anchor
(Section~\ref{app:method-memory}).
Measured seconds per epoch for each method are reported in Appendix~C.


\section{Experimental Details}
\label{app:experiments}

This section gives the details deferred from \MTexp: the datasets, the
architecture and training configuration, the evaluation protocol, results
across seeds, the competitor and ablation protocols, and the cells that
depart from the common recipe. Method-level quantities, meaning route
construction, loss weights, and the physics residual, are in
Appendix~B.

\subsection{Datasets}
\label{app:data}

All six tasks are drawn from PDEBench. Table~\ref{tab:app-data} gives the
grid, the state size, the split, and the fraction of each released dataset
that was used. Four of the six tasks are subsampled: the released
trajectory counts are far larger than the training budget requires, and
using a fixed fraction keeps the six tasks comparable in the amount of data
each operator sees.

\begin{table}[t]
\centering
\small
\begin{tabular}{@{}lcccc@{}}
\toprule
Task & Grid & Ch. & Train/Test & Used \\
\midrule
Adv-1D     & 1024    & 1 & 1000/1000 & 20\% \\
Burgers-1D & 1024    & 1 & 2000/400  & 24\% \\
CFD-1D     & 1024    & 3 & 2000/400  & 24\% \\
NS-2D      & $128^2$ & 4 & 1000/200  & 10\% \\
DR-2D      & $128^2$ & 2 & 800/200   & 100\% \\
DS-1D      & 1024    & 1 & 800/200   & 100\% \\
\bottomrule
\end{tabular}
\caption{Datasets. ``Ch.'' is the number of state channels and ``Used'' the
fraction of the released trajectories drawn on. Counts are trajectories.}
\label{tab:app-data}
\end{table}

The two flow tasks are the PDEBench compressible Navier--Stokes
benchmarks in one and two dimensions. The one-dimensional case carries density, velocity, and
pressure; the two-dimensional case carries density, two velocity
components, and pressure. Diffusion--reaction is the FitzHugh--Nagumo
system in two dimensions and diffusion--sorption is a nonlinear
boundary-driven scalar equation, the only task in the suite that is not
posed on a periodic domain.

\subsection{Architecture and Training Configuration}
\label{app:config}

Every run uses Adam at learning rate $10^{-3}$ with gradient-norm clipping
at $1.0$. The learning rate halves every
quarter of the run's epoch budget. This schedule is defined relative to the
run's own length, so a hundred-epoch fine-tune halves its rate every
twenty-five epochs while the thousand-epoch baseline it starts from halves
every two hundred and fifty. Anchor weights, their ramp lengths, and the
route settings are in Appendix~B; the ramp shape used in each regime is
listed with the per-cell configuration in the released code.

Table~\ref{tab:app-config} gives the architecture and epoch budget per
task. Three cells use a larger network than the rest of their row: the
convolutional backbone on NS-2D, and both spectral backbones on DR-2D. In
each case the smaller network failed to train usefully and the substitution
was applied to every method in that cell, so comparisons within a cell are
like-for-like while comparisons of a substituted cell against a
non-substituted one are not.

\begin{table*}[t]
\centering
\small
\begin{tabular}{@{}lc ccc ccc ccc ccc@{}}
\toprule
& & \multicolumn{3}{c}{Epochs}
& \multicolumn{3}{c}{FNO}
& \multicolumn{3}{c}{RNO}
& \multicolumn{3}{c}{TC-Conv} \\
\cmidrule(lr){3-5} \cmidrule(lr){6-8} \cmidrule(lr){9-11} \cmidrule(lr){12-14}
Task & Batch & Base & ASG & FT
& $m$ & $w$ & $L$ & $m$ & $w$ & $L$ & $m$ & $w$ & $L$ \\
\midrule
Adv-1D     & 8  & 1000 & 500  & 100 & 32 & 64  & 4 & 32 & 64 & 4 & 32 & 64 & 4 \\
Burgers-1D & 8  & 2000 & 2000$^{a}$ & 100 & 32 & 64  & 4 & 32 & 64 & 4 & 32 & 64 & 4 \\
CFD-1D     & 16 & 1000 & 500  & 100 & 48 & 128 & 4 & 32 & 64 & 4 & 32 & 64 & 4 \\
NS-2D      & 8  & 1000 & 500  & 100 & 20 & 32  & 4 & 20 & 32 & 4 & -- & 96 & 6 \\
DR-2D      & 8  & 1000 & 500  & 100 & 20 & 64  & 4 & 20 & 64 & 4 & 12 & 32 & 4 \\
DS-1D      & 8  & 1000 & 500  & 100 & 32 & 64  & 4 & 32 & 64 & 4 & 32 & 64 & 4 \\
\bottomrule
\end{tabular}
\caption{Architecture and epoch budget. $m$ is the number of retained
spectral modes, $w$ the channel width, $L$ the number of layers. ``FT'' is
the fine-tuning budget, applied on top of the baseline checkpoint, so an
ASG-FT run sees the baseline budget plus a hundred epochs. Learning rate is
$10^{-3}$. DS-1D appends
coordinate channels to the input, without which all backbones collapse to a
flat field. $^{a}$ the convolutional backbone trains from scratch for 500
epochs on this task.}
\label{tab:app-config}
\end{table*}

Budgets are not matched across methods. On five of six tasks, the one-step
baseline receives twice the epochs of ASG trained from scratch, and on the
Burgers-1D convolutional cell it receives four times as many, so where ASG
improves on the baseline in those cells it does so on a smaller budget.

\paragraph{Residual activation and weights.}
The physics residual is active in the fixed-step from-scratch runs for the
FNO and RNO backbones on NS-2D, DR-2D, and DS-1D. Every other fixed-step
cell, and every fine-tuned run in Table~1 of the main text, is anchor-only,
as the note to that table records. The residual weights for the active
cells are set in the released configuration files.

\subsection{Evaluation Protocol}
\label{app:eval}

A rollout is scored against the recorded trajectory at each step by
relative $L_2$, averaged over the $N$ test trajectories:
\begin{equation}
\label{eq:rel-l2}
e_k=\frac{1}{N}\sum_{i=1}^{N}
\frac{\norm{\widehat{u}^{\,k}_i-u^{k}_i}_2}{\norm{u^{k}_i}_2},
\end{equation}
where $\widehat{u}^{\,k}_i$ is the prediction at step $k$ of trajectory $i$
and $u^{k}_i$ the recorded state. The per-step errors are then aggregated
over a window $W$ by geometric mean,
\begin{equation}
\label{eq:gmean}
\mathrm{GMean}=\exp\!\Big(\tfrac{1}{\abs{W}}
\textstyle\sum_{k\in W}\log e_k\Big),
\end{equation}
which weights relative rather than absolute changes and so is not dominated
by the late steps of a long rollout.

Two windows are reported. The training-horizon window covers the first
fifty steps, ten on NS-2D. The full-rollout window covers the maximum
available length: two hundred steps on Adv-1D, Burgers-1D, DR-2D, and
DS-1D, one hundred on CFD-1D, and twenty on NS-2D. The full-rollout window
is four times the training horizon of \MTexp\ on every task, where the
training horizon is the trajectory window used in training: fifty steps on
Adv-1D, Burgers-1D, DR-2D, and DS-1D, twenty-five on CFD-1D, and five on
NS-2D. The anchoring window $T$ of Appendix~B is a sub-window of this and
is shorter on every task. Long-horizon evaluation on CFD-1D
and DR-2D reads a separately generated extension of the trajectory files
rather than the file used for training.

\paragraph{Non-finite steps.}
The geometric mean is taken over the finite, positive per-step errors in
the window. A rollout that becomes non-finite partway through is therefore
scored on the steps before that point rather than penalized, and its
reported value reflects a shorter window than its row-mates. This affects
one cell: the convolutional baseline on Burgers-1D in the fixed-step
regime, where two of the three seeds become non-finite inside the window
while the third remains finite throughout. The reported value for that cell
is consequently more favorable to the baseline than a like-for-like
comparison would be, and the divergence is the finding rather than the
number.

\subsection{Results Across Seeds}
\label{app:seeds}

Every cell is run at three seeds and all reported values are averages
across them. Table~\ref{tab:pdebench-horizon-seedavg} gives the
training-horizon results with the across-seed spread, and the competitor
tables of Section~\ref{app:competitors} give per-seed values.

\begin{table*}[t]\centering
\caption{Training-horizon GMean, in-distribution rollout window of $n{=}50$
steps ($n{=}10$ on NS-2D), mean $\pm$ sample standard deviation across
three seeds. An asterisk marks a cell whose across-seed spread exceeds half
its mean; in those cells the reported average is not a stable summary of
three similar runs. We report the average and never the best seed, marked
or not. Bold marks the best of \{Baseline, ASG, ASG-FT\} within each
operator class, per row. The marker is used in this table only. $^{\P}$
fewer than three seeds contributed: the others become non-finite inside the
window and are excluded by the aggregator
(Section~\ref{app:eval}), so this entry reflects a shorter and easier
rollout than its row-mates.}
\label{tab:pdebench-horizon-seedavg}
\footnotesize
\setlength{\tabcolsep}{4pt}
\begin{tabular}{l l r rrr rrr}
\toprule
& & & \multicolumn{3}{c}{Step-Conditioned} & \multicolumn{3}{c}{Fixed-Step} \\
\cmidrule(lr){4-6} \cmidrule(lr){7-9}
PDE & Backbone & $n$ & Baseline & ASG-Data & ASG-Data-FT & Baseline & ASG-Hyb & ASG-Hyb-FT \\
\midrule
Adv-1D & FNO & 50 & 0.267 $\pm$ 0.000 & 0.265 $\pm$ 0.002 & \textbf{0.264 $\pm$ 0.005} & 0.267 $\pm$ 0.000 & \textbf{0.007 $\pm$ 0.002} & 0.267 $\pm$ 0.000 \\
Adv-1D & RNO & 50 & 0.267 $\pm$ 0.000 & \textbf{0.264 $\pm$ 0.001} & 0.267 $\pm$ 0.000 & 0.267 $\pm$ 0.000 & 0.268 $\pm$ 0.002 & \textbf{0.267 $\pm$ 0.000} \\
Adv-1D & TC-Conv & 50 & 0.267 $\pm$ 0.000 & \textbf{0.034 $\pm$ 0.011*} & 0.267 $\pm$ 0.000 & 0.267 $\pm$ 0.000 & \textbf{0.011 $\pm$ 0.005*} & 0.267 $\pm$ 0.000 \\
\midrule
Burgers-1D & FNO & 50 & 0.589 $\pm$ 0.047 & 0.507 $\pm$ 0.056 & \textbf{0.479 $\pm$ 0.006} & 0.667 $\pm$ 0.066 & 0.525 $\pm$ 0.098 & \textbf{0.482 $\pm$ 0.005} \\
Burgers-1D & RNO & 50 & 0.760 $\pm$ 0.023 & 0.563 $\pm$ 0.095 & \textbf{0.496 $\pm$ 0.013} & 0.639 $\pm$ 0.047 & 0.537 $\pm$ 0.144 & \textbf{0.468 $\pm$ 0.004} \\
Burgers-1D & TC-Conv & 50 & 0.738 $\pm$ 0.226* & \textbf{0.192 $\pm$ 0.007} & 0.284 $\pm$ 0.119* & 0.679$^{\P}$ & \textbf{0.340 $\pm$ 0.015} & 0.534 $\pm$ 0.139* \\
\midrule
CFD-1D & FNO & 50 & 0.632 $\pm$ 0.010 & \textbf{0.554 $\pm$ 0.006} & 0.593 $\pm$ 0.006 & 0.698 $\pm$ 0.091 & \textbf{0.482 $\pm$ 0.007} & 0.490 $\pm$ 0.009 \\
CFD-1D & RNO & 50 & 0.682 $\pm$ 0.008 & 0.628 $\pm$ 0.058 & \textbf{0.592 $\pm$ 0.018} & 0.651 $\pm$ 0.087 & \textbf{0.484 $\pm$ 0.003} & 0.485 $\pm$ 0.002 \\
CFD-1D & TC-Conv & 50 & 0.712 $\pm$ 0.041 & 0.666 $\pm$ 0.074 & \textbf{0.617 $\pm$ 0.006} & 0.944 $\pm$ 0.070 & \textbf{0.573 $\pm$ 0.002} & 0.709 $\pm$ 0.216* \\
\midrule
NS-2D & FNO & 10 & 0.525 $\pm$ 0.054 & 0.532 $\pm$ 0.015 & \textbf{0.487 $\pm$ 0.010} & 0.611 $\pm$ 0.080 & \textbf{0.491 $\pm$ 0.001} & 0.502 $\pm$ 0.011 \\
NS-2D & RNO & 10 & 0.713 $\pm$ 0.375* & 0.525 $\pm$ 0.011 & \textbf{0.486 $\pm$ 0.006} & 0.569 $\pm$ 0.068 & \textbf{0.490 $\pm$ 0.002} & 0.491 $\pm$ 0.007 \\
NS-2D & TC-Conv & 10 & 0.741 $\pm$ 0.054 & \textbf{0.574 $\pm$ 0.006} & 0.586 $\pm$ 0.003 & 0.917 $\pm$ 0.303* & \textbf{0.565 $\pm$ 0.001} & 0.591 $\pm$ 0.013 \\
\midrule
DR-2D & FNO & 50 & 0.294 $\pm$ 0.004 & \textbf{0.264 $\pm$ 0.002} & 0.278 $\pm$ 0.006 & 0.292 $\pm$ 0.006 & \textbf{0.244 $\pm$ 0.001} & 0.278 $\pm$ 0.008 \\
DR-2D & RNO & 50 & 0.293 $\pm$ 0.003 & \textbf{0.262 $\pm$ 0.004} & 0.272 $\pm$ 0.006 & 0.298 $\pm$ 0.006 & \textbf{0.244 $\pm$ 0.001} & 0.280 $\pm$ 0.008 \\
DR-2D & TC-Conv & 50 & 0.105 $\pm$ 0.028* & \textbf{0.068 $\pm$ 0.023*} & 0.074 $\pm$ 0.014 & 0.095 $\pm$ 0.028* & \textbf{0.092 $\pm$ 0.053*} & 0.103 $\pm$ 0.089* \\
\midrule
DS-1D & FNO & 50 & 0.732 $\pm$ 0.009 & \textbf{0.084 $\pm$ 0.026*} & 0.542 $\pm$ 0.335* & 0.739 $\pm$ 0.006 & \textbf{0.060 $\pm$ 0.004} & 0.736 $\pm$ 0.001 \\
DS-1D & RNO & 50 & 0.739 $\pm$ 0.001 & \textbf{0.079 $\pm$ 0.021*} & 0.735 $\pm$ 0.001 & 0.739 $\pm$ 0.006 & \textbf{0.057 $\pm$ 0.011} & 0.736 $\pm$ 0.001 \\
DS-1D & TC-Conv & 50 & 0.653 $\pm$ 0.006 & \textbf{0.119 $\pm$ 0.019} & 0.642 $\pm$ 0.000 & 0.652 $\pm$ 0.013 & \textbf{0.123 $\pm$ 0.016} & 0.642 $\pm$ 0.000 \\
\bottomrule
\end{tabular}
\end{table*}

\subsection{Per-Step Curves and Predicted Fields}
\label{app:curves}

\begin{figure*}[t]
\centering
\includegraphics[width=0.49\textwidth]{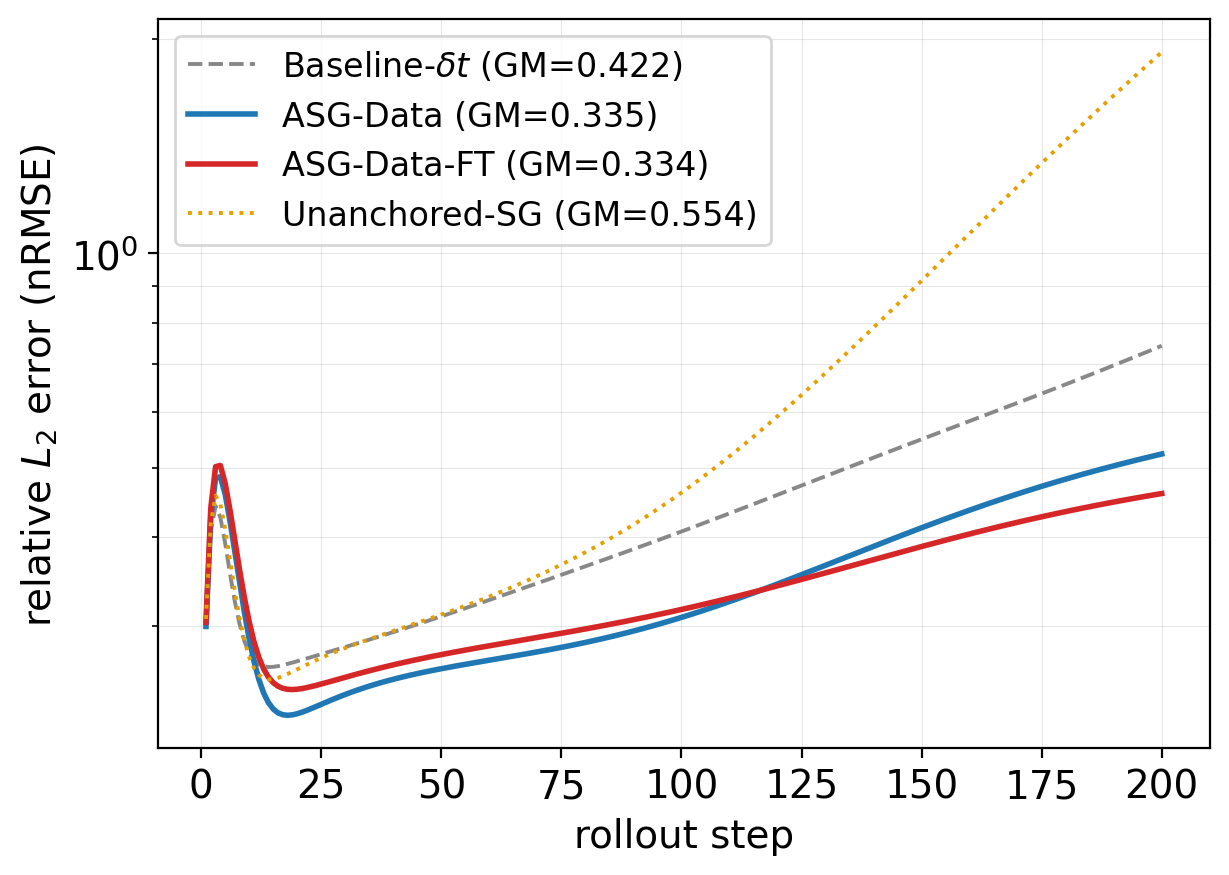}\hfill
\includegraphics[width=0.49\textwidth]{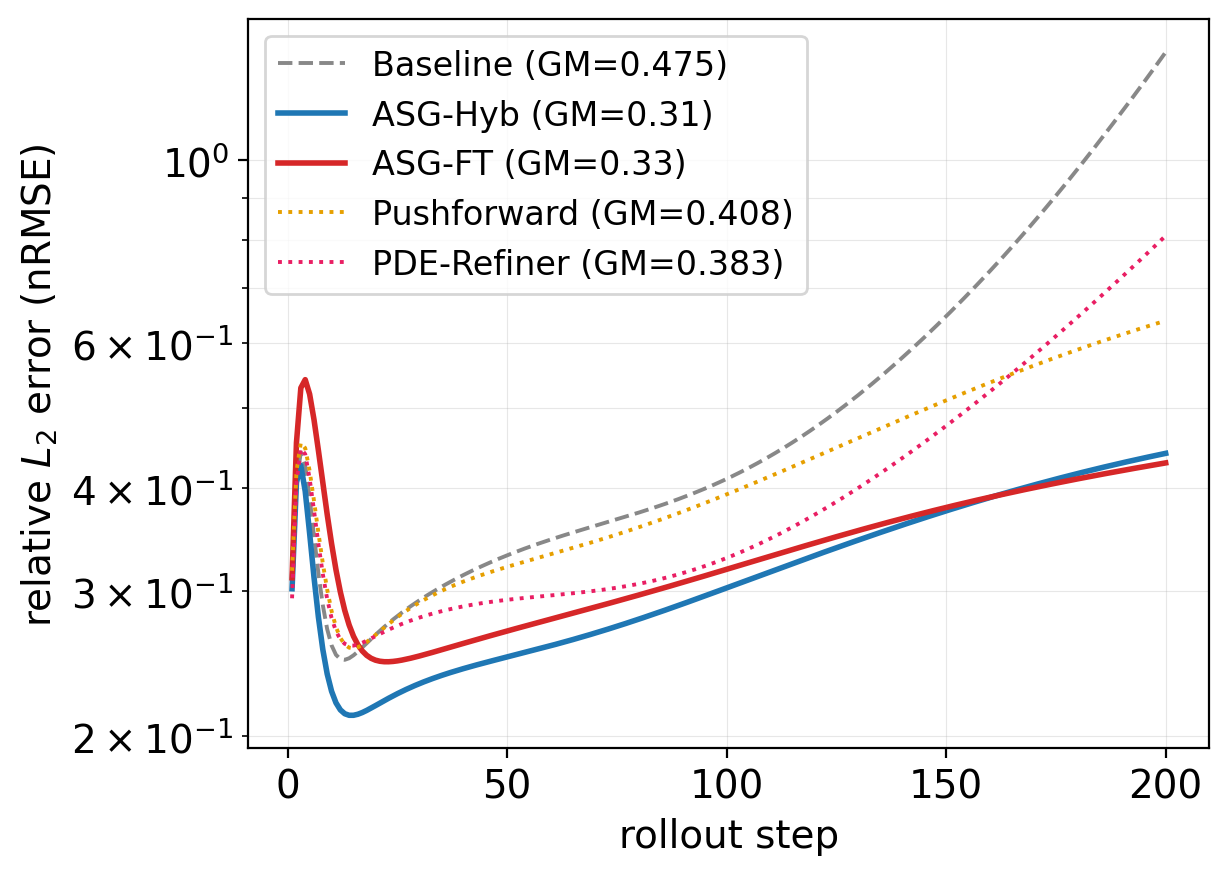}
\caption{Per-step relative $L_2$ over the full $200$-step rollout, DR-2D,
FNO, single run. Left: step-conditioned, against the unanchored
semigroup-consistency competitor; ``Baseline-$\delta t$'' is the
step-conditioned one-step baseline. Right: fixed-step, against pushforward
and iterative refinement. Legend values are geometric means over the
window; the panel axis labels write nRMSE for the quantity defined in
Eq.~\eqref{eq:rel-l2}. The unanchored, pushforward, and refinement values
coincide with the DR-2D entries of Table~2 of the main text. On the left
the unanchored penalty ends above the baseline it was meant to improve.}
\label{fig:app-curves-dr2d}
\end{figure*}

\begin{figure}[t]
\centering
\includegraphics[width=\columnwidth]{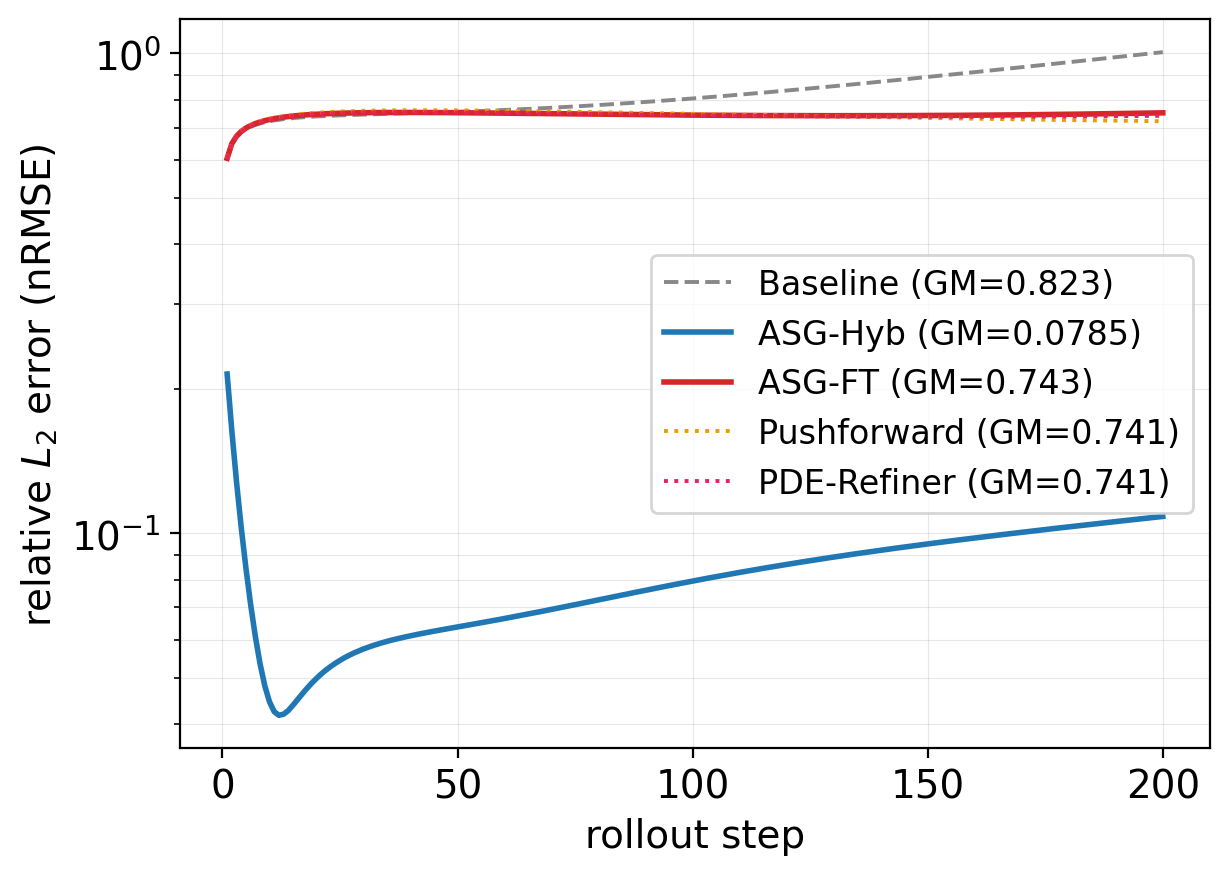}
\caption{Per-step relative $L_2$, DS-1D, FNO, fixed-step, single run. The
baseline, both competitors, and the fine-tuned anchored variant converge
onto a common plateau near $0.74$; only the jointly trained anchored run
leaves it. The plateau is the saturation mode of
Section~\ref{app:failure-modes}, and the coincidence of the fine-tuned
curve with it is the reversion analyzed in
Section~\ref{app:ft-reversion}.}
\label{fig:app-curves-ds1d}
\end{figure}

\begin{figure*}[t]
\centering
\includegraphics[width=\textwidth]{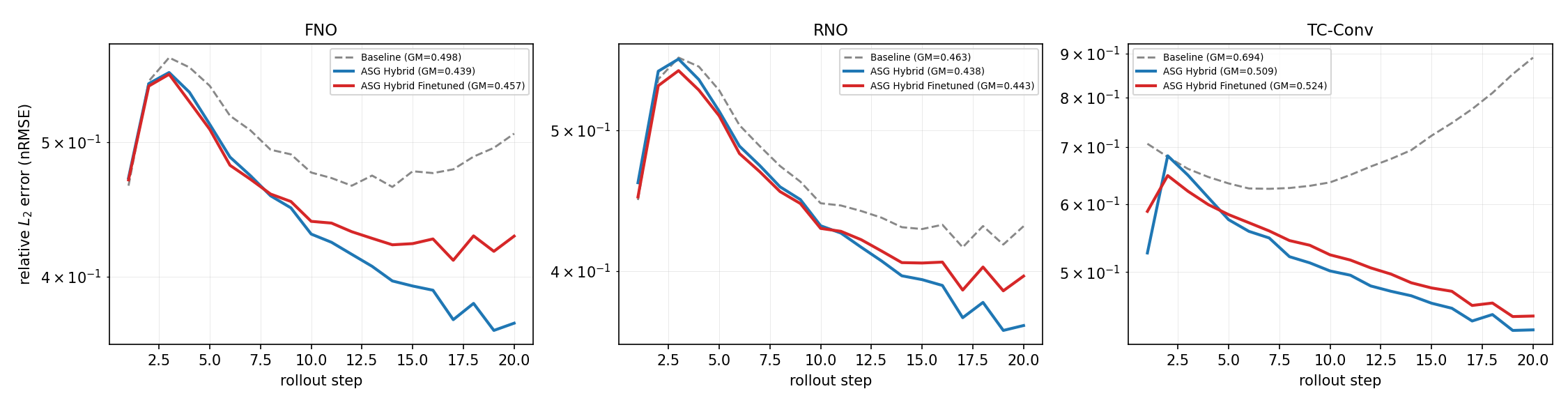}
\caption{Per-step relative $L_2$, NS-2D, fixed-step, all three backbones,
single run, over the full $20$-step window. The anchored variants separate
from the baseline within the first few steps and hold the separation, but
every curve is still falling at the end of the window, so the window is
too short for compounding to be the thing being measured. This is the
setting the main text describes as gaining seed stability more than
accuracy.}
\label{fig:app-curves-ns2d}
\end{figure*}

\begin{figure*}[t]
\centering
\includegraphics[width=\textwidth]{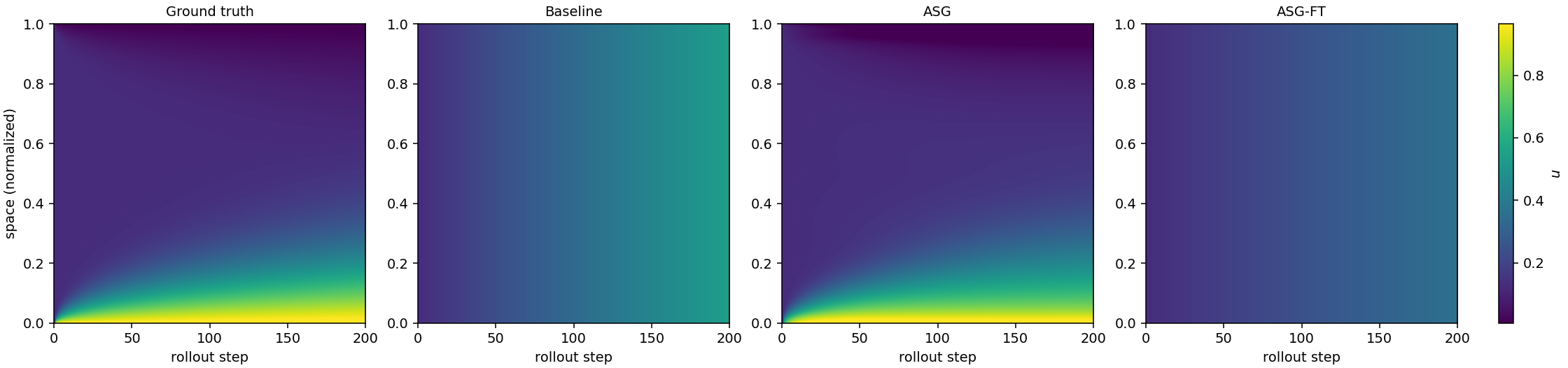}
\caption{DS-1D, FNO, fixed-step, $200$-step rollout, single run: recorded solution, baseline, anchored,
and fine-tuned anchored. Space is normalized with the driven boundary at
the bottom. The baseline and the fine-tuned run are close to spatially
uniform; the anchored run tracks the front.}
\label{fig:app-fields-ds1d}
\end{figure*}

\MTexp\ defers per-step curves here. Figures~\ref{fig:app-curves-dr2d}
to~\ref{fig:app-curves-ns2d} give them for the cells in which the
competitors were run, and Figure~\ref{fig:app-fields-ds1d} gives predicted
fields for the task with the largest measured gain.

\paragraph{Provenance.}
These curves are individual runs from the exploratory sweep that produced
Table~\ref{tab:ablation-phys}, not the three-seed averages of Tables~1
and~2 of the main text, so the legend values agree with that table rather
than with those. The competitor values are the exception: the unanchored,
pushforward, and refinement legends coincide with the corresponding entries
of Table~2 up to rounding, and these curves are the per-step record behind
those entries. The anchored curves for the fixed-step cells shown carry the
physics residual, since these are cells in which it is active
(Section~\ref{app:config}); the largest such difference is DS-1D, where
this run reaches $0.0785$ against the three-seed mean of $0.102$ in
Table~1.

\paragraph{What the curves show.}
Three shapes recur. On DR-2D the error falls over the first twenty steps,
turns, and grows for the rest of the rollout, with the anchored curves
turning later and rising more slowly than the baseline; both competitors
track the baseline's shape and separate from it only in level. On DS-1D the
baseline, both competitors, and the fine-tuned anchored variant sit on a
common plateau near $0.74$ from roughly step twenty-five onward, while the
jointly trained anchored run sits an order of magnitude below it: the
saturation mode of Section~\ref{app:failure-modes} and the fine-tuning
reversion of Section~\ref{app:ft-reversion} appear in one panel. On NS-2D
the rollout is short enough that all curves are still falling at the end of
the window, and the separation is correspondingly modest.

\paragraph{Predicted fields.}
Figure~\ref{fig:app-fields-ds1d} shows the DS-1D solution over the full
rollout for the baseline, the anchored run, and the fine-tuned anchored
run. The recorded solution carries a sorption front that enters at the
driven boundary and spreads inward. The baseline reproduces neither the
front nor its motion: its field is close to uniform in space and drifts
slowly upward in time, which is the collapse onto a near-flat field that
\MTexp\ reports. The anchored run tracks the front over all two hundred
steps. The fine-tuned run returns to a near-uniform field, at a lower level
than the baseline's, consistent with the reversion in
Section~\ref{app:ft-reversion}.

This panel is a training trajectory rather than a test one. It is included
because the failure it shows is a failure on data the operator was fitted
to, which is a stronger statement than the same failure on held-out data,
and because it is the only place in this work where the saturated
prediction itself is displayed rather than inferred from an error curve.

\subsection{Competitors}
\label{app:competitors}

Three competitors are evaluated: an unanchored semigroup-consistency
penalty, pushforward training, and iterative refinement. Each was tuned per
cell, with its penalty weight or its method-specific hyperparameters swept
and the best configuration reported. Selection uses the same metric that is
reported, full-rollout GMean on a single seed, and the selected
configuration is then run at all three seeds. The anchored objective is not
tuned per cell and uses one weight throughout (Appendix~B), so per-cell
selection, where it matters, favors the competitors. Per-seed values are
reported for the recurrent and convolutional backbones throughout this
section; the FNO aggregates for all three competitors are those of
Table~2 in the main text.

\paragraph{Unanchored consistency.}
This competitor is the direct empirical test of \MTpropdeg. Its penalty
compares model-generated routes against one another with no recorded
target, and the proposition predicts that minimizing it need not control
the one-step error or the rollout error.
Table~\ref{tab:app-competitor-sweep} gives the weight sweep and
Table~\ref{tab:app-competitors-unanchored} the selected configuration
across three seeds.

The measured behavior matches the prediction in a specific way. On the two
cells where the one-step baseline blows up entirely, reaching GMeans of
order $10^{7}$, the unanchored penalty keeps the rollout bounded without
recovering accuracy: near unity in every seed on CFD-1D, and on Burgers-1D
in one seed of three, with the other two bounded at order $10^{2}$ against
the baseline's $10^{7}$. On Adv-1D a relative $L_2$ near
$0.7$ is the level a constant field attains; the recurrent backbone sits at
it in every seed, and the convolutional one leaves it in a single seed of
three. A functional of the learned family alone can enforce
that the family agrees with itself, and agreement is compatible with being
uniformly wrong.

\begin{table*}[t]\centering
\small
\caption{Penalty-weight sweep for the unanchored competitor, single seed,
full-rollout GMean, for the recurrent and convolutional backbones. Bold
marks the selected weight, used for all three
seeds in Table~\ref{tab:app-competitors-unanchored}. ``div@$N$'' records
that the rollout became non-finite at step $N$; the GMean is then taken
over the finite steps before it, so a diverged cell is scored on a shorter
window than a bounded one. For context on the two cells where this
competitor bounds a rollout the one-step baseline does not, the
corresponding baseline GMeans are $3.17\times10^{7}$ on Burgers-1D and
$7.38\times10^{7}$ on CFD-1D, both with the convolutional backbone and both
fully diverged.}
\label{tab:app-competitor-sweep}
\begin{tabular}{l l lll}
\toprule
PDE & Backbone & $\lambda=0.01$ & $\lambda=0.1$ & $\lambda=1.0$ \\
\midrule
Adv-1D & RNO & 0.714 (div@106) & 0.714 (div@106) & \textbf{0.712 (div@107)} \\
Adv-1D & TC-Conv & 0.769 (div@105) & 0.727 (div@118) & \textbf{0.712 (div@107)} \\
\midrule
Burgers-1D & RNO & 1.461 (div@70) & 1.364 (div@62) & \textbf{1.256 (div@93)} \\
Burgers-1D & TC-Conv & 1.153 (div@54) & \textbf{1.078 (div@63)} & 1.252 (div@47) \\
\midrule
CFD-1D & RNO & \textbf{0.579} & 0.585 & 0.591 \\
CFD-1D & TC-Conv & 0.650 & 0.736 & \textbf{0.627} \\
\midrule
NS-2D & RNO & 0.444 & 0.446 & \textbf{0.439} \\
NS-2D & TC-Conv & 0.818 (div@17) & 1.122 (div@12) & \textbf{0.662} \\
\midrule
DR-2D & RNO & 0.466 & 0.461 & \textbf{0.443} \\
DR-2D & TC-Conv & 0.225 & \textbf{0.146} & 0.236 \\
\midrule
DS-1D & RNO & 0.784 & \textbf{0.708} & 0.713 \\
DS-1D & TC-Conv & 0.533 & \textbf{0.458} & 0.556 \\
\bottomrule
\end{tabular}
\end{table*}

\begin{table*}[t]\centering
\small
\caption{Unanchored competitor at its selected weight, full-rollout GMean
of relative $L_2$, per seed, for the recurrent and convolutional
backbones; the FNO aggregates for this competitor appear in Table~2 of the
main text. The rightmost column is the geometric mean
across the three seeds.}
\label{tab:app-competitors-unanchored}
\begin{tabular}{l l rrr r}
\toprule
PDE & Backbone & seed A & seed B & seed C & GMean \\
\midrule
Adv-1D & RNO & 0.712 & 0.713 & 0.709 & 0.711 \\
Adv-1D & TC-Conv & 0.712 & 0.423 & 0.712 & 0.598 \\
\midrule
Burgers-1D & RNO & 1.256 & 0.668 & 0.819 & 0.883 \\
Burgers-1D & TC-Conv & 1.020 & 287.237 & 118.209 & 32.591 \\
\midrule
CFD-1D & RNO & 0.579 & 0.627 & 0.653 & 0.619 \\
CFD-1D & TC-Conv & 0.763 & 0.788 & 0.646 & 0.730 \\
\midrule
NS-2D & RNO & 0.439 & 0.438 & 0.438 & 0.438 \\
NS-2D & TC-Conv & 0.662 & 0.641 & 0.684 & 0.662 \\
\midrule
DR-2D & RNO & 0.377 & 0.461 & 1.112 & 0.578 \\
DR-2D & TC-Conv & 0.146 & 0.235 & 0.193 & 0.188 \\
\midrule
DS-1D & RNO & 0.708 & 0.754 & 0.800 & 0.753 \\
DS-1D & TC-Conv & 0.458 & 0.519 & 0.476 & 0.484 \\
\bottomrule
\end{tabular}
\end{table*}

\paragraph{Pushforward and refinement.}
Table~\ref{tab:app-competitors-fixed} gives both competitors. Neither is
uniformly stable: pushforward diverges on the convolutional backbone for
Burgers-1D and CFD-1D and reaches GMeans above $20$ on NS-2D, while
refinement diverges on Burgers-1D for both backbones shown. Where both are
stable they are competitive with the one-step baseline and, on DR-2D with
the convolutional backbone, better than the anchored objective.

\begin{table*}[t]\centering
\small
\caption{Pushforward and iterative-refinement competitors, full-rollout
GMean of relative $L_2$, per seed, for the recurrent and convolutional
backbones. $>\!10^4$ marks a rollout that exceeded relative $L_2$ of
$10^3$ within the window. $\dagger$ fewer than three seeds contributed;
$\ddagger$ a diverged seed was excluded from the across-seed GMean, so that
entry summarizes one run rather than three and is not comparable to the
fully converged rows.}
\label{tab:app-competitors-fixed}
\begin{tabular}{l l l rrr r}
\toprule
PDE & Backbone & Method & seed A & seed B & seed C & GMean \\
\midrule
Adv-1D & RNO & Pushforward & 0.714 & 0.714 & 0.714 & 0.714 \\
Adv-1D & RNO & Refinement & 0.714 & 0.714 & 0.714 & 0.714 \\
Adv-1D & TC-Conv & Pushforward & 0.712 & 0.712 & 0.714 & 0.712 \\
Adv-1D & TC-Conv & Refinement & 0.714 & 0.714 & 0.714 & 0.714 \\
\midrule
Burgers-1D & RNO & Pushforward & 1.777 & 1.259 & 0.744 & 1.185 \\
Burgers-1D & RNO & Refinement & $>\!10^4$ & $>\!10^4$ & $>\!10^4$ & diverged \\
Burgers-1D & TC-Conv & Pushforward & $>\!10^4$ & $>\!10^4$ & $>\!10^4$ & diverged \\
Burgers-1D & TC-Conv & Refinement & 3625.197 & $>\!10^4$ & $>\!10^4$ & 3625.197$^{\dagger\ddagger}$ \\
\midrule
CFD-1D & RNO & Pushforward & 42.965 & 2.808 & 1.174 & 5.213 \\
CFD-1D & RNO & Refinement & 0.692 & 0.673 & 0.812 & 0.723 \\
CFD-1D & TC-Conv & Pushforward & $>\!10^4$ & $>\!10^4$ & $>\!10^4$ & diverged \\
CFD-1D & TC-Conv & Refinement & 0.760 & 0.758 & 0.800 & 0.772 \\
\midrule
NS-2D & RNO & Pushforward & 0.480 & 0.587 & 0.467 & 0.509 \\
NS-2D & RNO & Refinement & 0.678 & 0.551 & 0.720 & 0.645 \\
NS-2D & TC-Conv & Pushforward & 8.987 & 13.380 & 75.314 & 20.844 \\
NS-2D & TC-Conv & Refinement & 0.861 & 0.859 & 0.842 & 0.854 \\
\midrule
DR-2D & RNO & Pushforward & 0.867 & 1.441 & 0.669 & 0.942 \\
DR-2D & RNO & Refinement & 0.797 & 0.884 & 1.021 & 0.896 \\
DR-2D & TC-Conv & Pushforward & 0.095 & 0.072 & 0.138 & 0.098 \\
DR-2D & TC-Conv & Refinement & 0.152 & 0.237 & 0.230 & 0.202 \\
\midrule
DS-1D & RNO & Pushforward & 0.781 & 0.741 & 0.755 & 0.759 \\
DS-1D & RNO & Refinement & 0.742 & 0.741 & 0.742 & 0.742 \\
DS-1D & TC-Conv & Pushforward & 0.506 & 0.505 & 0.498 & 0.503 \\
DS-1D & TC-Conv & Refinement & 0.495 & 0.494 & 0.500 & 0.496 \\
\bottomrule
\end{tabular}
\end{table*}

\subsection{Ablations}
\label{app:ablations}

\paragraph{Anchor weight, step-conditioned.}
Table~\ref{tab:ablation-lambda-data} sweeps the anchor weight for
fine-tuning over five values including the deployed one. Burgers-1D and
CFD-1D respond mildly and close to monotonically over a factor of twenty in
the weight, with a spread of at most $0.15$ across a row.

\paragraph{Anchor and residual weights, fixed-step.}
Table~\ref{tab:ablation-lambda-hyb} sweeps the two weights jointly for the
cells that carry a physics residual. The grids in the two tables are not
points on a common curve: they cover different training recipes, and within
the fixed-step cells the deployed weight differs between training from
scratch and fine-tuning. The fixed-step grid brackets the sweep's reference
fine-tuning weight; it does not contain the from-scratch weight, and no run
at the from-scratch weight exists for the fine-tuning recipe.

DS-1D is flat in both tables, spanning $0.005$ across all nine grid points
of the fixed-step sweep and sitting at the baseline level for every weight
in the step-conditioned sweep, while the deployed checkpoints for this task
reach $0.06$ to $0.12$. The deployed pipeline uses learning-rate and
schedule settings beyond either sweep's fixed recipe, so both rows likely
reflect an optimization-stability gap rather than genuine insensitivity to
the weight, and neither should be read as evidence that the anchor weight
does not matter on this task.

\begin{table*}[t]\centering
\footnotesize
\caption{Anchor-weight sensitivity, step-conditioned regime (ASG-Data-FT,
single seed, 100-epoch fine-tune from the deployed baseline). GMean over
100 rollout steps. Bold marks the best value per row.}
\label{tab:ablation-lambda-data}
\begin{tabular}{l l r r r r r}
\toprule
PDE & Backbone & $\lambda_{\mathrm{anc}}{=}0.05$ & $0.1$ & $0.2$ & $0.5$ & $1.0$ \\
\midrule
Burgers-1D & FNO & 0.674 & 0.590 & 0.598 & 0.548 & \textbf{0.522} \\
Burgers-1D & RNO & 0.626 & 0.622 & 0.507 & 0.513 & \textbf{0.506} \\
Burgers-1D & TC-Conv & \textbf{0.383} & 0.390 & 0.401 & 0.417 & 0.386 \\
\midrule
CFD-1D & FNO & 0.532 & 0.544 & \textbf{0.526} & 0.536 & 0.540 \\
CFD-1D & RNO & 0.525 & 0.523 & 0.516 & 0.512 & \textbf{0.508} \\
CFD-1D & TC-Conv & 0.669 & 0.649 & 0.589 & 0.586 & \textbf{0.568} \\
\midrule
DS-1D & FNO & 0.742 & 0.742 & 0.742 & 0.742 & \textbf{0.742} \\
DS-1D & RNO & \textbf{0.742} & 0.743 & 0.743 & 0.743 & 0.743 \\
DS-1D & TC-Conv & \textbf{0.567} & 0.569 & 0.568 & 0.568 & 0.570 \\
\bottomrule
\end{tabular}
\end{table*}

\begin{table*}[t]\centering
\footnotesize
\caption{Joint anchor-weight and residual-weight sensitivity, fixed-step
regime (ASG-Hyb with residual, single seed, 100-epoch fine-tune). GMean
over 20 rollout steps for NS-2D and 100 for DS-1D; ``final'' is the
relative $L_2$ at the last step of that window. The sweep is centred on
$\lambda_{\mathrm{anc}}{=}0.2$, $\lambda_{\mathrm{phys}}{=}0.25$; the
Table~1 fine-tuned runs of the main text are anchor-only, as its note
records, so these runs are a separate residual-carrying fine-tuning
recipe. Bold
marks the best cell per block and per metric. On NS-2D the two metrics
agree. On DS-1D they invert: the window average prefers the smallest
residual weight while the final-step error prefers the middle one,
consistently across both backbones and all three anchor weights, so a
residual weight chosen on the window average is not the one that leaves the
rollout in the best state at the end of the window.}
\label{tab:ablation-lambda-hyb}
\begin{tabular}{@{}ll rrr c rrr@{}}
\toprule
& & \multicolumn{3}{c}{GMean over window}
& & \multicolumn{3}{c}{Final step} \\
\cmidrule(lr){3-5} \cmidrule(lr){7-9}
$\lambda_{\mathrm{anc}}$ & Backbone
& $\lambda_{\mathrm{phys}}{=}0.1$ & $0.25$ & $0.5$
& & $0.1$ & $0.25$ & $0.5$ \\
\midrule
\multicolumn{9}{@{}l}{\textit{NS-2D}, window 20} \\
0.1 & FNO & \textbf{0.4448} & 0.4473 & 0.4522 & & \textbf{0.3783} & 0.3790 & 0.3840 \\
0.2 & FNO & 0.4453 & 0.4479 & 0.4513 & & 0.3793 & 0.3784 & 0.3793 \\
0.4 & FNO & 0.4456 & 0.4465 & 0.4532 & & 0.3798 & 0.3798 & 0.3843 \\
0.1 & RNO & 0.4421 & 0.4452 & 0.4499 & & 0.3815 & 0.3811 & 0.3827 \\
0.2 & RNO & 0.4434 & 0.4455 & 0.4496 & & 0.3863 & 0.3830 & 0.3837 \\
0.4 & RNO & \textbf{0.4405} & 0.4443 & 0.4480 & & \textbf{0.3775} & 0.3784 & 0.3800 \\
\midrule
\multicolumn{9}{@{}l}{\textit{DS-1D}, window 100} \\
0.1 & FNO & 0.7421 & 0.7428 & 0.7466 & & 0.7545 & 0.7436 & 0.7457 \\
0.2 & FNO & 0.7423 & 0.7424 & 0.7457 & & 0.7558 & 0.7438 & 0.7448 \\
0.4 & FNO & \textbf{0.7420} & 0.7432 & 0.7455 & & 0.7538 & \textbf{0.7435} & 0.7446 \\
0.1 & RNO & 0.7421 & 0.7431 & 0.7465 & & 0.7549 & \textbf{0.7435} & 0.7455 \\
0.2 & RNO & \textbf{0.7420} & 0.7426 & 0.7463 & & 0.7540 & 0.7437 & 0.7454 \\
0.4 & RNO & 0.7423 & 0.7429 & 0.7464 & & 0.7560 & \textbf{0.7435} & 0.7454 \\
\bottomrule
\end{tabular}
\end{table*}

\paragraph{Physics residual.}
Table~\ref{tab:ablation-phys} separates the residual from the anchoring
term on three tasks. The residual is decisive on DS-1D, where it cuts the
error by an order of magnitude over both the baseline and the
anchoring-only variant, and the diffusion--sorption generator is the
best-conditioned in the suite. On DR-2D it adds a modest gain for the
spectral backbones and is neutral to harmful for the convolutional one. On
NS-2D, where the generator is stiffer, it matches or trails anchoring alone
for the spectral backbones. The NS-2D and DR-2D datasets are generated by
finite-volume solvers, so the spectral residual is only approximate on
them; this is the sense of the qualification in \MTexp. The benefit appears
contingent on how well the
underlying dynamics are resolved on the discretization the residual uses,
which is consistent with the order counting of
Appendix~\ref{app:method-consistency}.

\begin{table}[t]\centering
\footnotesize
\caption{Separating the physics residual from the anchoring term,
fixed-step regime. GMean of relative $L_2$ over the test horizon, lower is
better. This ablation was a check on
whether the residual was worth carrying; its cells are individual runs, not
averages, and its evaluation window differs from the main tables, so its
baseline column will not match theirs.}
\label{tab:ablation-phys}
\begin{tabular}{@{}l l rrrrr@{}}
\toprule
PDE & BB & Base & ASG & ASG-FT & {+}res & {+}res-FT \\
\midrule
NS-2D & FNO & 0.498 & 0.476 & 0.457 & 0.439 & 0.447 \\
NS-2D & RNO & 0.463 & 0.513 & 0.443 & 0.438 & 0.445 \\
NS-2D & TC & 0.694 & 0.509 & 0.524 & 0.658 & 0.642 \\
\midrule
DR-2D & FNO & 0.475 & 0.322 & 0.330 & 0.310 & 0.324 \\
DR-2D & RNO & 0.433 & 0.336 & 0.320 & 0.353 & 0.321 \\
DR-2D & TC & 0.117 & 0.043 & 0.089 & 0.048 & 0.098 \\
\midrule
DS-1D & FNO & 0.823 & 0.495 & 0.743 & 0.079 & 0.742 \\
DS-1D & RNO & 0.763 & 0.449 & 0.747 & 0.074 & 0.743 \\
DS-1D & TC & 0.540 & 0.203 & 0.488 & 0.249 & 0.430 \\
\bottomrule
\end{tabular}
\end{table}

\subsection{Multi-Step Training Control}
\label{app:mst}

For fixed-step operators the anchored objective with a single launch
($A=\{0\}$) is multi-step training (MST; Appendix~B). Comparing the two at
the same epoch count isolates what the additional launches contribute.
Table~\ref{tab:app-mst} gives the FNO cells on the three tasks where both
were run at three seeds, and Table~\ref{tab:app-mst-other} the remaining
cells. Table~\ref{tab:app-mst-budget} gives MST a longer budget.

The additional launches are a clear gain only on DS-1D, where ASG-Hyb is
ahead at every seed and at both checkpoints. On Adv-1D at the final
checkpoint and on Burgers-1D the two tie, and in the other cells the
ordering is mixed. MST is cheaper per epoch (Section~\ref{app:cost}): at
matched wall-clock time it matches ASG-Hyb on DS-1D, while on Adv-1D a
longer MST run becomes unstable at one seed and diverges at a still longer
budget. In the fixed-step regime, therefore, much of the gain of the
anchored objective over the one-step baseline is shared with multi-step
supervision, which is the reading of Remark~1 of the main text.

\begin{table}[t]\centering
\small
\caption{MST (one launch) against ASG-Hyb (four launches), FNO, fixed-step,
same epoch count, full-rollout GMean, mean over three seeds. ``best'' and
``final'' are the selected and the last checkpoint. On Adv-1D and
Burgers-1D one seed is a verified like-for-like pair; the others differ in
learning-rate schedule or stopped before the full budget. $^{a}$~two seeds.}
\label{tab:app-mst}
\begin{tabular}{@{}l l rr r@{}}
\toprule
Task & Ckpt & MST & ASG-Hyb & ratio \\
\midrule
Adv-1D     & best  & 0.0317 & 0.0186 & 1.71 \\
Adv-1D     & final & 0.0298 & 0.0294 & 1.01 \\
Burgers-1D & best  & 0.6441 & 0.6139 & 1.05 \\
Burgers-1D & final & 0.6401 & 0.6718 & 0.95$^{a}$ \\
DS-1D      & best  & 0.2426 & 0.1015 & 2.39 \\
DS-1D      & final & 0.2350 & 0.1196 & 1.96 \\
\bottomrule
\end{tabular}
\end{table}

\begin{table}[t]\centering
\small
\caption{MST against ASG-Hyb in the remaining cells, final checkpoint, mean
over seeds. CFD-1D uses the registry recipe and a 100-step rollout. $^{a}$~two
seeds.}
\label{tab:app-mst-other}
\begin{tabular}{@{}l l r r@{}}
\toprule
Cell & Budget & MST & ASG-Hyb \\
\midrule
CFD-1D, FNO & registry      & 0.6065 & 0.5711 \\
CFD-1D, RNO & registry      & 0.5348 & 0.5641 \\
DR-2D, FNO  & 400 ep.       & 0.3961 & 0.3388$^{a}$ \\
DR-2D, FNO  & 400{+}100 ep. & 0.3195 & 0.3152 \\
DR-2D, RNO  & 400 ep.       & 0.4268 & 0.4761$^{a}$ \\
DR-2D, RNO  & 400{+}100 ep. & 0.3341 & 0.4065 \\
\bottomrule
\end{tabular}
\end{table}

\begin{table}[t]\centering
\small
\caption{MST with longer budgets, FNO, final checkpoint, against ASG-Hyb at
500 epochs. ``matched'' is the epoch count at which MST uses the wall-clock
time of the ASG-Hyb run.}
\label{tab:app-mst-budget}
\begin{tabular}{@{}l l rr r@{}}
\toprule
Task & MST epochs & mean & worst seed & ASG-Hyb \\
\midrule
Adv-1D & 1210 (matched) & 0.1102 & 0.2547 & 0.0294 \\
Adv-1D & 2500           & 79.2   & 238    & 0.0294 \\
DS-1D  & 1230 (matched) & 0.1107 & 0.1396 & 0.1196 \\
DS-1D  & 1600           & 0.1071 & 0.1149 & 0.1196 \\
\bottomrule
\end{tabular}
\end{table}

\subsection{Residual-Only and Anchor-Only Arms}
\label{app:arms}

Table~\ref{tab:app-arms} separates the two terms of ASG-Hyb on the cells
that carry the physics residual, at three seeds. The combined objective is
best in four of the six cells. The exceptions are DR-2D with RNO, where
each single term is better than the combination, and NS-2D with RNO, where
the anchor alone is slightly ahead. On DS-1D the anchor carries most of
the gain and the residual adds to it. At the final checkpoint the ordering
is the same in every cell except DR-2D with FNO, where the residual-only
arm ($0.3969$) falls behind the anchor-only arm.

\begin{table}[t]\centering
\small
\caption{Residual-only and anchor-only arms of ASG-Hyb, fixed-step,
full-rollout GMean, mean over three seeds, selected checkpoint (best where
it exists, otherwise final).}
\label{tab:app-arms}
\begin{tabular}{@{}l l rrrr@{}}
\toprule
Task & BB & Base & Residual & Anchor & Both \\
\midrule
NS-2D & FNO & 0.7717 & 0.4753 & 0.4466 & \textbf{0.4385} \\
NS-2D & RNO & 0.8091 & 0.4807 & \textbf{0.4299} & 0.4378 \\
DR-2D & FNO & 0.4293 & 0.3371 & 0.3828 & \textbf{0.3152} \\
DR-2D & RNO & 0.5115 & \textbf{0.3266} & 0.3764 & 0.4065 \\
DS-1D & FNO & 0.7696 & 0.4918 & 0.1549 & \textbf{0.1015} \\
DS-1D & RNO & 0.7496 & 0.5354 & 0.1206 & \textbf{0.0950} \\
\bottomrule
\end{tabular}
\end{table}

\subsection{Spread Weight}
\label{app:spread}

Table~\ref{tab:app-spread} retrains six data-anchor cells with the spread
weight set to zero. The spread term helps on NS-2D and DR-2D and is neutral
on Adv-1D, CFD-1D and DS-1D. On Burgers-1D the run with the spread term
becomes unstable by the final checkpoint ($8.2$ and $14.0$ at the two
seeds); at the selected checkpoint it is ahead ($0.759$ against $1.122$),
but several of those checkpoints were saved before the anchor weight
reached its full value. The spread term lowers the disagreement between
route endpoints at the initial state in every cell except Adv-1D, where it
is already negligible.

\begin{table}[t]\centering
\small
\caption{Spread weight $0.1$ against $0$, step-conditioned, final
checkpoint, mean over two seeds. ``Disagr.'' is the mean disagreement
between route endpoints launched from the initial state.}
\label{tab:app-spread}
\begin{tabular}{@{}l rr rr@{}}
\toprule
& \multicolumn{2}{c}{GMean} & \multicolumn{2}{c}{Disagr.} \\
\cmidrule(lr){2-3}\cmidrule(lr){4-5}
Cell & $0.1$ & $0$ & $0.1$ & $0$ \\
\midrule
Adv-1D, FNO     & 0.664  & 0.665 & 0.0016 & 0.0016 \\
Burgers-1D, FNO & 11.122 & 0.908 & 0.1377 & 0.1498 \\
CFD-1D, RNO     & 0.674  & 0.675 & 0.1690 & 0.1768 \\
NS-2D, FNO      & 0.560  & 0.603 & 0.1709 & 0.1860 \\
DR-2D, TC-Conv  & 0.131  & 0.177 & 0.0424 & 0.0466 \\
DS-1D, FNO      & 0.274  & 0.265 & 0.0159 & 0.0179 \\
\bottomrule
\end{tabular}
\end{table}

\subsection{Training Cost}
\label{app:cost}

Table~\ref{tab:app-cost} gives seconds per training epoch. The anchored
objectives cost $12.6$ to $44.8$ times the one-step baseline per epoch for
ASG-Hyb and $11.2$ to $21.4$ times the step-conditioned baseline for
ASG-Data. Pushforward costs about twice the baseline and PDE-Refiner about
the same in training, but PDE-Refiner applies $K$ refinement passes at
every inference step, while both anchored objectives leave inference
unchanged.

\begin{table*}[t]\centering
\small
\caption{Seconds per training epoch, FNO, seed 1, one NVIDIA A100, median
over epochs 2 to 10 of a ten-epoch run. Ratios are to the fixed-step
baseline, except for ASG-Data, whose ratio is to the step-conditioned
baseline. $^{a}$~not applicable: this cell samples independent
single-launch windows and has no launch set to reduce. $^{b}$~four model
calls per snapshot. $^{c}$~first of the two training phases only.}
\label{tab:app-cost}
\begin{tabular}{@{}l rrrrr rr@{}}
\toprule
& \multicolumn{5}{c}{Fixed-step} & \multicolumn{2}{c}{Step-conditioned} \\
\cmidrule(lr){2-6}\cmidrule(lr){7-8}
Task & Baseline & Pushforward & PDE-Refiner & MST & ASG-Hyb & Baseline & ASG-Data \\
\midrule
Adv-1D     & 0.27 & 0.56 (2.1$\times$) & 0.30 (1.1$\times$) & 1.42 (5.3$\times$) & 3.42 (12.6$\times$) & 0.28 & 5.28 (18.7$\times$) \\
Burgers-1D & 0.27 & 0.58 (2.1$\times$) & 0.28 (1.0$\times$) & 1.45 (5.3$\times$) & 3.51 (12.9$\times$) & 0.29 & 5.42 (18.9$\times$) \\
CFD-1D     & 0.26 & 0.64 (2.4$\times$) & 0.30 (1.1$\times$) & n/a$^{a}$ & 4.73 (18.0$\times$) & 0.89$^{b}$ & 19.10 (21.4$\times$)$^{b}$ \\
NS-2D      & 0.40 & 0.84 (2.1$\times$) & 0.39 (1.0$\times$) & 7.42 (18.7$\times$)$^{c}$ & 17.75 (44.6$\times$)$^{c}$ & 0.38 & 7.64 (19.9$\times$) \\
DR-2D      & 0.70 & 1.60 (2.3$\times$) & 0.71 (1.0$\times$) & 12.83 (18.4$\times$)$^{c}$ & 31.20 (44.8$\times$)$^{c}$ & 0.70 & 7.82 (11.2$\times$) \\
DS-1D      & 0.29 & 0.58 (2.0$\times$) & 0.28 (1.0$\times$) & 3.69 (12.9$\times$) & 8.83 (30.8$\times$) & 0.27 & 5.29 (19.3$\times$) \\
\bottomrule
\end{tabular}
\end{table*}

\subsection{Task Selection}
\label{app:task-selection}

The six tasks span advection-dominated, reaction-dominated, and
diffusion-dominated behavior, together with two flow problems that develop
steep gradients. Appendix~A distinguishes an expansive
regime, in which one-step error compounds along the rollout, from a
dissipative one in which it does not.

We classify the tasks as in \MTexp: Burgers-1D and CFD-1D expansive,
Adv-1D approximately neutral, and NS-2D, DR-2D, and DS-1D dissipative,
with DS-1D boundary-driven and therefore outside the autonomous analysis.
The classification follows the character of the governing equations rather
than a measured constant, and should be read as a qualitative statement
about the equations rather than as a measurement. It organizes the
discussion in Appendix~A, and no quantitative claim rests on
it.

\subsection{Failure Modes}
\label{app:failure-modes}

Two distinct failure modes appear in the baselines, and the distinction
matters for Appendix~A.

The first is divergence. The rollout error grows without bound and becomes
non-finite within the window. This occurs on the Navier--Stokes and
advection-dominated tasks and is the mode the geometric growth of
\MTthmroll\ describes.

The second is saturation. The rollout error rises to a fixed level and
stays there for the remainder of the window rather than growing: near
$0.267$ on Adv-1D and near $0.74$ on DS-1D, consistently across seeds and
backbones, as the baseline columns of
Table~\ref{tab:pdebench-horizon-seedavg} show with across-seed standard
deviations at or below $0.009$. The constancy of the level across seeds and
architectures, and its stability over hundreds of steps, indicates a stable
attractor of the learned map rather than accumulating error. A model that
has converged to a wrong fixed point is not sensitive to perturbations in
the way a diverging one is, so the Lipschitz constant governing
\MTthmroll\ does not describe it. This is the mechanism
Appendix~\ref{app:regime} invokes for the large gains on DS-1D and Adv-1D,
tasks for which the bound itself predicts little.

We report the saturation levels as measured. On DS-1D the saturated
prediction is displayed in Figure~\ref{fig:app-fields-ds1d} and is close to
uniform in space, so on that task the attractor is approximately a constant
field rather than a structured wrong solution. Whether the level
corresponds to a temporal or spatial mean of the recorded solution, and
whether the Adv-1D plateau has the same character, would need the predicted
fields for the remaining cells, which were not retained.

\subsection{Fine-Tuning Reversion on Adv-1D}
\label{app:ft-reversion}

\MTexp\ flags as an open question that the step-conditioned fine-tuned
variants revert to the baseline level on Adv-1D for RNO and TC-Conv, while
joint training from scratch does not, and defers the analysis here. Three
observations bound the explanation.

First, the reverted level is the saturation level of
Section~\ref{app:failure-modes}. The fine-tuned Adv-1D rollouts sit at the
same attractor as the baselines, with across-seed deviations at or below
$0.002$ in Table~\ref{tab:pdebench-horizon-seedavg}: fine-tuning does not
partially recover and then fall back, it never leaves the attractor. The
same holds visibly on DS-1D, where the fine-tuned curve lies on the
baseline plateau from the first steps
(Figure~\ref{fig:app-curves-ds1d}) and its predicted field is
near-uniform like the baseline's
(Figure~\ref{fig:app-fields-ds1d}).

Second, the anchor weight is not the lever. The step-conditioned sweep of
Table~\ref{tab:ablation-lambda-data} shows the same pattern on DS-1D, the
other saturating task: under the fine-tuning recipe the result is flat to
three decimals across a factor of twenty in the weight, while training from
scratch with the same objective reaches $0.06$ to $0.12$
(Table~\ref{tab:pdebench-horizon-seedavg}). Whatever separates the two
recipes, it is not the size of the anchoring term.

Third, the reversion is not universal: the spectral backbone recovers to
$0.695$ under the same fine-tuning recipe (\MTexp), so the attractor's
basin is escapable in principle at this budget for at least one
parameterization.

Together these support the reading given in the conclusion of the main
text: the anchor appears to shape the loss basin during training rather
than to correct a converged solution, and a checkpoint that has already
converged to a stable wrong fixed point is not moved off it by adding the
anchored term for a hundred epochs at a reduced learning rate. The direct
tests, longer fine-tuning budgets, larger fine-tuning learning rates, or
partial reinitialization before fine-tuning, were not run; we record the
question as open rather than settled.

\subsection{Reproducibility}
\label{app:repro}

\paragraph{Seeds.}
Each cell runs at three seeds. The seed initializes the Python, NumPy, and
PyTorch generators, including all CUDA devices, once per invocation before
model construction. Deterministic convolution kernels are not enabled, so
runs are seeded but not bitwise reproducible on GPU; re-running a seed
reproduces the qualitative result and not the exact number.

\paragraph{Compute.}
All runs used a single NVIDIA A100 with 40\,GB of memory, on a shared
multi-GPU machine. Seconds per epoch for every method are in
Section~\ref{app:cost}.

\paragraph{Software.}
Python 3.9, PyTorch 1.13.1 with CUDA 11.7 and cuDNN 8.5, NumPy 1.26, SciPy
1.13, h5py 3.14. The released code includes a reconstructed environment
specification. The original environment was not captured at run time, so
the specification records the environment the code runs in rather than a
lockfile taken during training.

\subsection{Deviations from the Uniform Recipe}
\label{app:deviations}

Table~\ref{tab:app-deviations} collects every cell that departs from the
common configuration, with the reason.

\begin{table}[t]
\centering
\small
\begin{tabular}{@{}p{0.28\columnwidth}p{0.64\columnwidth}@{}}
\toprule
Cell & Deviation \\
\midrule
CFD-1D, TC-Conv
& Operator sub-cycles at a quarter of the recorded step; full-step training
  produces non-finite weights for this backbone. Applied to the baseline
  and the anchored run alike, so the cell is internally consistent. The
  physics residual carries the recorded step rather than the sub-step, so
  its discretized time derivative is four times smaller than the true rate
  on this cell. \\
\addlinespace
CFD-1D, TC-Conv, step-conditioned
& Training from scratch diverges; the reported result fine-tunes the
  baseline with a reduced anchor weight and a longer ramp. \\
\addlinespace
CFD-1D, FNO, step-conditioned
& An initial fine-tune diverged at the full anchoring window and was
  replaced by a gentler configuration. \\
\addlinespace
CFD-1D, all backbones
& Three-phase curriculum: one hundred epochs on data alone, one hundred and
  fifty at a shortened anchoring window of five steps, then the full
  window. No other task uses a curriculum. \\
\addlinespace
Burgers-1D, TC-Conv
& Anchored run trains from scratch for five hundred epochs against a
  two-thousand-epoch baseline. \\
\addlinespace
NS-2D, TC-Conv, fine-tuned
& Anchor weight $0.2$ with a fifty-epoch ramp, against $0.5$ elsewhere. \\
\addlinespace
DR-2D, spectral backbones
& The anchored run continues past its initial budget with the anchoring
  window extended from twenty steps to thirty. \\
\addlinespace
NS-2D and DR-2D, enlarged networks
& See Section~\ref{app:config}. \\
\bottomrule
\end{tabular}
\caption{Cells that depart from the common recipe.}
\label{tab:app-deviations}
\end{table}
\end{document}